\documentclass[10pt,twocolumn,letterpaper]{article}

\usepackage[pagenumbers]{cvpr} 

\usepackage{colortbl,tabularx}
\usepackage{multirow}

\definecolor{cvprblue}{rgb}{0.21,0.49,0.74}
\usepackage[pagebackref,breaklinks,colorlinks,allcolors=cvprblue]{hyperref}

\def\confName{CVPR}
\def\confYear{2027}

\title{Same Look, Different Physics: Active Online Physical Identification for Precise Manipulation}

\author{
Weixing Chen$^{* 1,2}$ \quad
Yue Chen$^{* 1}$ \quad
Tianhao Cai$^{1}$ \quad
Tao Pu$^{2}$ \quad
Yang Liu$^{\dagger 1,2}$ \quad
Liang Lin$^{1,2,3}$ \\
$^{1}$Sun Yat-sen University \qquad $^{2}$X-Era AI Lab \qquad $^{3}$Peng Cheng Laboratory\\
{\tt\small \{chenwx228, cheny2639\}@mail2.sysu.edu.cn, \{putao5, liuy856, linlng\}@mail.sysu.edu.cn,} \\
{\tt\small caitianhao755@gmail.com}
}

\begin{document}
\maketitle

\begingroup
\renewcommand\thefootnote{}\footnote{$^{*}$Equal contribution. $^{\dagger}$Corresponding author.}
\addtocounter{footnote}{-1}
\endgroup

\begin{abstract}
Objects with identical appearances can exhibit different contact dynamics due to hidden mass distributions and friction, making precise manipulation difficult from static RGB observations alone. We propose \textbf{A}ctive-\textbf{P}robing \textbf{S}ystem \textbf{I}dentification (\textbf{AP-SysID}), a modular framework that uses a lightweight MLP with fewer than \textbf{60K} parameters and separates physical identification from downstream action planning. Following an interact, identify, and plan principle, AP-SysID estimates friction and planar center of mass from interaction history, with dedicated probing providing additional motion responses. A lightweight estimator predicts physical parameters, which are projected onto a feasible assembly domain and exposed as an explicit state to downstream planners. Physical estimates are updated after interactions while network weights remain frozen during deployment. To evaluate this framework under controlled physical variations, we introduce \textbf{VIP-Bench}, a benchmark of \textbf{V}isually \textbf{I}dentical objects with different \textbf{P}hysics, comprising paired visible- and hidden-counterweight conditions. AP-SysID provides an explicit physical state interface for downstream planners, such as MPC and agentic systems. Experiments demonstrate IoU gains exceeding 10 percentage points with MPC and improved manipulation with agentic systems. With only 23 real-world interaction responses and simulation replay for adaptation, AP-SysID further improves real-robot manipulation across multiple downstream systems while keeping estimator weights frozen during deployment. Code is available at \url{https://hcplab-sysu.github.io/AP-SysID/}.
\end{abstract}

    \section{Introduction}
\begin{figure}[t]
\centering
\includegraphics[width=\columnwidth]{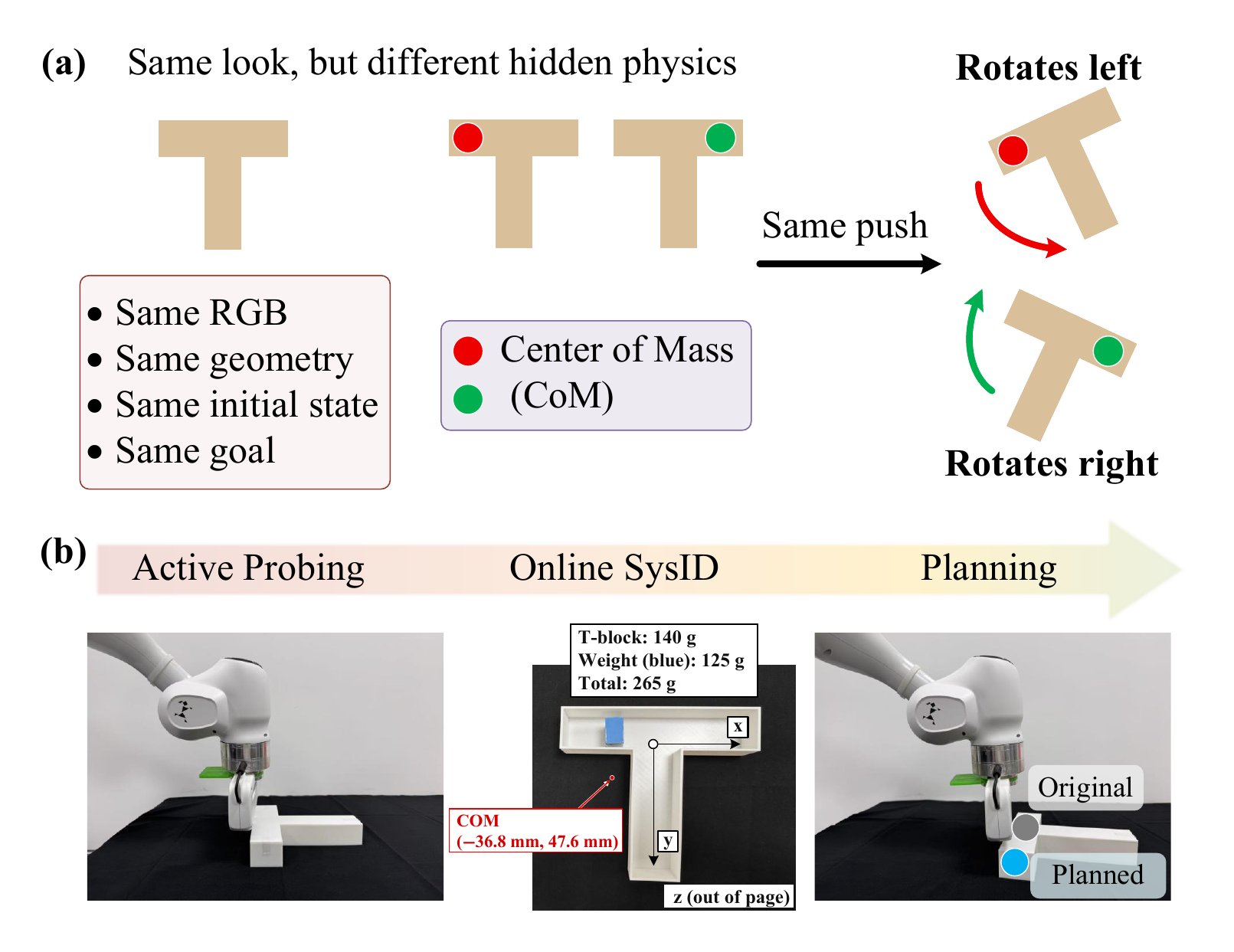}
\caption{\textbf{Physical ambiguity between T-block twins.} Identical observations can hide different centers of mass. The same initial action then produces different rotational responses.}
\label{fig:physical_ambiguity}
\end{figure}

In contact-rich robotic manipulation, control performance depends not only on geometric perception but also on the underlying dynamics of the manipulated object. Static RGB observations cannot reveal the internal mass distribution of an object or the sliding friction between the object and its supporting surface. Consequently, objects with identical visual appearances can exhibit substantially different dynamical responses during physical contact. As shown in Figure~\ref{fig:physical_ambiguity}a, two T-shaped blocks in a top-down view can share the same CAD geometry, texture, initial pose, and language instruction. However, different internal counterweight placements can shift the centers of mass to opposite sides of the pushing line of action, leading to different rotational responses under the same push. Vision-only policies or frozen vision-language-action models (VLAs) read identical static inputs and therefore produce the exact same initial action distribution~\cite{brohan2023rt2,kim2024openvla}. The same push then induces opposing net torques, replacing the intended translational motion with severe spinning and task failure. Following recent work, this setting is referred to as physical ambiguity~\cite{mandil2026spots}, where identical observations correspond to different hidden physical identities. This failure mode confirms that passive visual observation alone is insufficient for high-precision contact manipulation~\cite{jang2026ravla,kim2024openvla}.

Existing research addresses physical variations along several directions, yet none provides a standalone, physically constrained state interface that transfers across planners. Explicit system identification techniques estimate physical parameters directly from interaction data~\cite{kang2026sling,memmel2024asid,yu2017uposi}. However, the recovered parameters are typically bound to narrow task-specific policies, single-task calibration routines, or offline reconstruction pipelines, preventing reuse across different planners. Implicit temporal adaptation methods instead compress physical differences into latent history variables, while world-model approaches learn action-conditioned dynamics for planning~\cite{kumar2021rma,liang2024rmaarms,selim2025metakoopman,yin2026ddpwm}. Because these models rely on black-box latent representations, physical constraints cannot be enforced directly, and parameter semantics cannot be inspected or exchanged across instances. Action verification and rearrangement methods filter candidate actions without changing policy weights, yet they discard accumulated dynamical beliefs instead of maintaining a persistent per-instance state. Recent agentic frameworks organize tools and episodic memories at a semantic level, but rarely expose instance-level physics as an updatable decision state~\cite{liu2026phyagentos,xie2026pushtagentic,yu2026stayloop}. Embodied manipulation therefore still lacks an explicit, physically constrained, and online-updatable physical state layer readable by independent downstream planners.

To address this challenge, we propose \textbf{A}ctive-\textbf{P}robing \textbf{S}ystem \textbf{I}dentification (\textbf{AP-SysID}), a lightweight plug-in module that separates physical identification from downstream action planning through an explicit physical state interface. Following an interact, identify, and plan principle, the pipeline decouples physical estimation from action planning into independently replaceable modules. To expose physical properties absent from static pixels, it constructs a causal history from visual object poses, robot states and execution references~\cite{memmel2024asid}. Starting from a fixed physical prior, initial interactions excite dynamical residuals, allowing a frozen lightweight MLP to estimate the planar center of mass and base friction. These estimates are projected onto a feasible assembly domain, then provided to downstream planners and policies to guide their actions. After each interaction, new observations update the physical state while estimator weights remain frozen during deployment. This allows AP-SysID to support different decision systems while keeping physical identification separate from action planning.

To evaluate manipulation under controlled physical variation, we introduce \textbf{VIP-Bench}, a benchmark of \textbf{V}isually \textbf{I}dentical objects with different \textbf{P}hysics. Its paired visible-counterweight (T-Vis) and hidden-counterweight (T-Hid) conditions share scenes, initial poses, targets, and physical parameters, differing only in counterweight visibility. We evaluate AP-SysID as a plug-in physical identification module across diverse planning and policy architectures in simulation, and further validate its real-world applicability with MPC, VLM policy, and agentic systems on physical hardware. In the main simulation comparison, AP-SysID improves mean IoU by 10.39 and 10.45 percentage points over fixed-physics MPC baselines on T-Vis and T-Hid, respectively. Integrating AP-SysID into PyRUA-Lean yields corresponding gains of 7.29 and 9.22 percentage points, demonstrating its utility beyond MPC. Ablations further examine estimator architecture, history processing, and explicit TCP-velocity inputs. With only 23 real-world interaction responses together with simulation replay for adaptation, AP-SysID improves mean terminal overlap across all three evaluated real-robot systems while keeping estimator weights frozen during deployment. These results support explicit physical identification as a reusable component for downstream manipulation systems in both simulation and the real world.

The main contributions of this work are summarized as follows.
\begin{itemize}
    \item We propose AP-SysID, a lightweight plug-in physical identification module that decouples physical estimation from downstream action planning. It updates an explicit physical belief through interaction while keeping network weights frozen during deployment.
    \item We introduce VIP-Bench, a benchmark of visually identical objects with different physics. Its paired T-Vis and T-Hid conditions share scenes and physical parameters while varying counterweight visibility, enabling controlled evaluation of manipulation under visible and hidden physical variation.

    \item We demonstrate the utility of AP-SysID across MPC, VLM policy, and agentic systems through simulation and real-robot experiments, showing that interaction-derived physical estimates improve manipulation across multiple downstream systems.
\end{itemize}

\section{Related Work}

\subsection{Explicit System Identification.}
Explicit system identification methods recover physical parameters directly from interaction histories to guide downstream robot control. Prior approaches regress dynamics from short trajectories for policy conditioning~\cite{yu2017uposi}, run active exploration for offline simulator calibration~\cite{memmel2024asid,kang2026sling}, or estimate explicit parameters from temporal and proprioceptive signals~\cite{chakrabarty2025patch,kang2026prime}. Although these works confirm that dynamics parameters are recoverable, their formulations tie estimates to specific task policies or offline retraining loops. Consequently, the recovered parameters are not validated as an independent online state when the downstream planner changes. In contrast, AP-SysID separates physical estimation from controller optimization, exposing a standalone, physically constrained state interface for online planning.

\subsection{Implicit Adaptation and Selection.}
Implicit adaptation and world-model methods absorb dynamical variations into learned latent states rather than explicit parameters. Motor adaptation and meta-learning frameworks encode interaction histories into latent vectors~\cite{kumar2021rma,liang2024rmaarms} or Koopman operators~\cite{selim2025metakoopman}. Action-conditioned world models similarly support planning and policy refinement in latent space~\cite{hansen2024tdmpc2,hafner2025dreamerv3,yang2024unisim,yang2026rise,yin2026ddpwm}, while multimodal and tactile models capture contact dynamics under physical ambiguity~\cite{mandil2026spots,ai2024robopack,higuera2025sparshx}. Related pushing frameworks pair residual dynamics with active exploration~\cite{zhong2026activepusher}, plan contact-implicit MPC from initial sight~\cite{bui2026pushanything}, guide geometric manipulation~\cite{li2026geometrypushing}, or build digital-twin benchmarks~\cite{mu2025robotwin}. In parallel, action verifiers score and filter candidate trajectories at test time without modifying underlying policy weights. However, latent representations do not enforce geometric bounds or instance-level exchange, specialized pushing controllers couple dynamics to fixed policies, and verifiers omit persistent physical beliefs. To address these limits, AP-SysID maintains an inspectable, bounded, and online-updatable physical state interface for downstream planners.

\subsection{VLAs and Agentic Systems.}
Vision-language-action (VLA) models and agentic frameworks extend robotic manipulation through large-scale semantic priors and structured tool orchestration. Recent VLAs map multimodal observations directly to actions~\cite{brohan2023rt2,brohan2023rt1,kim2024openvla}, train on cross-embodiment corpora~\cite{oneill2024openx}, or apply retrieval augmentation at test time~\cite{jang2026ravla}, complementing recent surveys~\cite{liu2024aligning}. Agentic robotics frameworks further organize verification services~\cite{liu2026phyagentos}, execute iterative improvement loops~\cite{yu2026stayloop}, or synthesize code for Push-T tasks~\cite{xie2026pushtagentic}. Although effective at semantic reasoning and workflow management, these architectures rarely store and update instance-level physics as an explicit state across contact steps. The explicit physical layer in AP-SysID can operate as a physical memory interface for VLAs, world models, and agentic planners.
\section{Method}

\begin{figure*}[t]
    \centering
    \includegraphics[width=\textwidth]{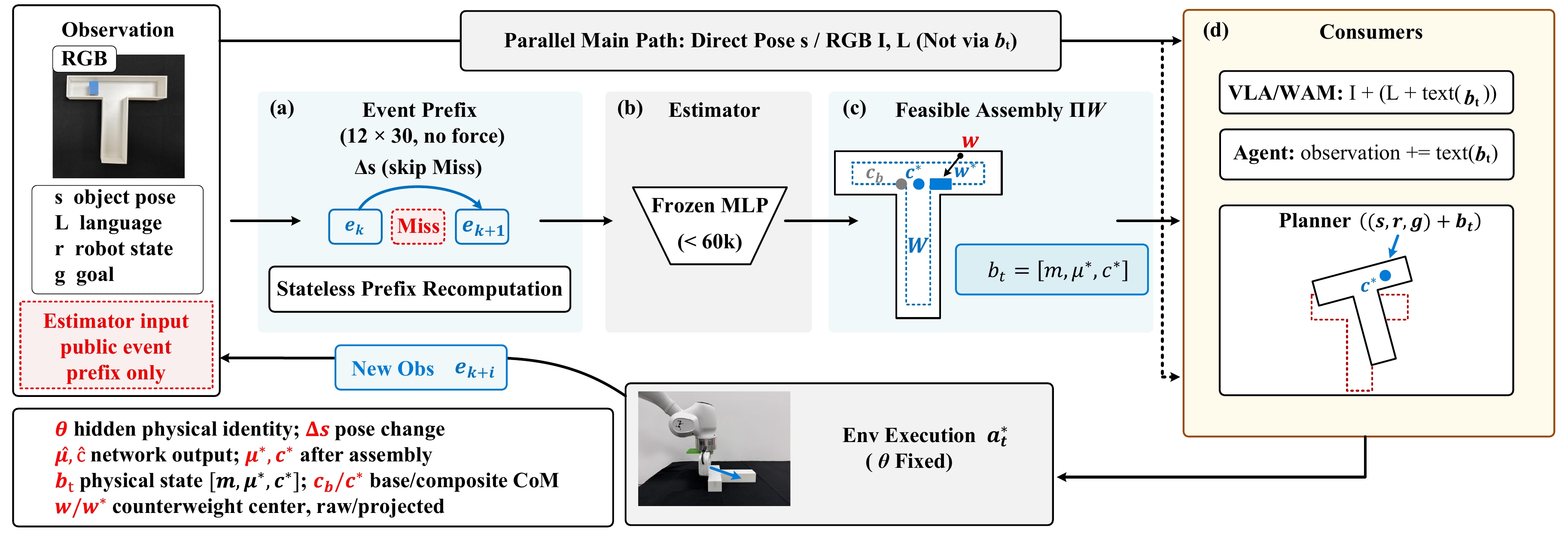}
    \caption{Mechanism of the AP-SysID pipeline. Public observations flow along a parallel main path directly to downstream consumers, while an isolated branch converts interaction histories into a four-scalar physical state. (a) Force-free event prefixes skip missing frames when computing pose displacements and recompute features statelessly. (b) A frozen lightweight MLP regresses friction and center-of-mass parameters. (c) A projection operator maps unconstrained counterweight estimates onto the feasible assembly domain to enforce valid physical configurations. (d) Downstream consumers integrate the projected state either as text appended to instructions or observations for VLA, WAM, and agentic backends, or directly into planner inertia and rollout dynamics.}
    \label{fig:method_pipeline}
\end{figure*}

AP-SysID converts hidden object dynamics into an explicit and inspectable physical state readable by arbitrary downstream planners. As shown in Figure~\ref{fig:method_pipeline}, the pipeline separates direct geometric observations on a parallel main path from an isolated four-stage identification branch. After each interaction, public observations are organized into an event history, processed by a frozen network, and projected onto a physically valid assembly domain. The resulting physical state is then passed alongside public observations to a downstream consumer for action selection. Three design principles govern this decoupled mechanism. First, the intermediate state remains explicit and inspectable with well-defined physical semantics. Second, physical identification and action planning are decoupled so that either module can be replaced independently. Third, the estimator operates strictly on public observations without accessing privileged dynamical ground truth. In this work, MPC planners, agentic systems, and vision-language policies directly consume this explicit state through a unified consumer interface.

\subsection{Overview and Formalization}

At decision step $t$, an observation is denoted as $o_t = (I_t, L, s_t, r_t, g_t)$, combining visual, linguistic, and geometric inputs. Specifically, $I_t$ is the RGB image, $L$ is the language instruction, $s_t$ is the planar object pose, $r_t$ is the robot state, and $g_t$ is the goal pose. The hidden physical identity is written as $\theta = (m, \mu, c_x, c_y)$, comprising total mass, bottom sliding friction, and planar center-of-mass coordinates in the object frame. Ground-truth parameters $\theta$ are used strictly for data generation, training supervision, and evaluation. This formulation addresses physical ambiguity, where distinct instances share identical observations $o_i = o_j$ while possessing different hidden dynamics $\theta_i \neq \theta_j$. Because internal mass distribution and contact friction do not alter the visual boundary, image-only policies yield identical initial action distributions regardless of frame count or model scale.

\paragraph{State Interface.} Rather than predicting actions directly, the identification branch outputs a four-scalar physical state vector given by
\begin{equation}
b_t = [m, \mu_t^*, c_{x,t}^*, c_{y,t}^*], \qquad m = m_b + m_w,
\end{equation}
where $m_b$ and $m_w$ denote the known masses of the base block and the counterweight. Their sum $m$ is a known public constant that is excluded from network inputs and predictions, and is restored directly during physical assembly. Before assembly, the estimator predicts only the base friction $\hat{\mu}_t$ and the composite planar center of mass $\hat{\mathbf{c}}_t = (\hat{c}_{x,t}, \hat{c}_{y,t})$ in the object frame. Vertical rotational inertia $I_{zz}$ is excluded from the decision interface and computed analytically from mass and assembled geometry to avoid unstable second-order regression.

Reusability across consumers is guaranteed by strict information isolation and stateless recomputation. As depicted in Figure~\ref{fig:method_pipeline}, ground-truth mass, friction, center of mass, counterweight geometry, true contact forces, and future actions are blocked from the estimator. Public geometric and visual observations travel along a parallel main path directly to downstream consumers, leaving the four-scalar state $b_t$ free of images and poses. Every estimate is recomputed from scratch over the current event prefix, keeping every decision fully inspectable.

\subsection{Physical State Estimation}

\paragraph{Causal Event Prefix.}
As shown in Figure~\ref{fig:method_pipeline}a, each delivered observation is encoded into a 12-scalar interaction event $e_k$. Each event combines tool center point (TCP) positions, planar object displacements, timing metadata, and validity flags while omitting counterweight visuals, contact force signals, and explicit TCP velocities. Specifically, the timing metadata records event intervals, response durations, and image ages, with per-dimension definitions provided in the supplementary material. To prevent dropped observations from introducing spurious motion, pose displacements $\Delta s$ are computed only across adjacent valid endpoints while skipping missing frames labeled as Miss. True zero-motion steps labeled as Zero are separated from missing frames via validity flags, and feature normalization uses training-split statistics. The most recent $T$ events are left-padded with Pad vectors and flattened into a $12T$-dimensional input, where $T$ equals 30 in the standard pipeline. At the first step without robot history, corresponding fields are zeroed, and the system reverts to a fixed geometric prior whenever valid motion data is absent.

\paragraph{Heteroscedastic Parameter Regression.}
The frozen estimator is a lightweight three-layer multilayer perceptron with input dimension $12T$, hidden widths of 128 and 64, six output units, and SiLU activations. Containing fewer than 60k parameters without recurrent states or attention, the network performs heteroscedastic regression over standardized means $\mathbf{a} \in \mathbb{R}^3$ and clipped log-variances $\boldsymbol{\ell} \in \mathbb{R}^3$. Training minimizes an equally weighted three-axis diagonal Gaussian negative log-likelihood loss formulated as
\begin{equation}
\begin{aligned}
\mathcal{L} &= \frac{1}{3}\sum_{j=1}^{3}\frac{1}{2}\left[\log(2\pi) + \ell_j + (\tilde{z}_j - a_j)^2 \exp(-\ell_j)\right],\\
\ell_j &\leftarrow \mathrm{clip}(\ell_j, -8, 4),
\end{aligned}
\end{equation}
where $\tilde{z}_j = (z_j - \bar{z}_j)/\sigma_j$ normalizes the supervision target $z = [\log \mu, c_x / c_{\mathrm{ref}}, c_y / c_{\mathrm{ref}}]$ using training-set statistics $\bar{z}_j$ and $\sigma_j$, and $c_{\mathrm{ref}}$ is a reference scale. During decoding, unstandardized means $A_j = \sigma_j a_j + \bar{z}_j$ and variances $V_j = \sigma_j^2 \exp(\ell_j)$ are recovered first. Friction is decoded via the log-normal expectation $\hat{\mu}_t = \exp(A_\mu + V_\mu / 2)$ to retain the variance correction, while the center of mass is scaled via $\hat{\mathbf{c}}_t = c_{\mathrm{ref}} \mathbf{A}_c$. Training data is gathered from frozen-MPC execution logs on independent scenes using public inputs and ground-truth labels, with split counts and hyperparameters reported in the supplementary material. For real-robot transfer, the simulation-pretrained estimator is adapted via simulation replay and a small set of real-world interaction responses, while all network weights remain frozen during deployment.

\paragraph{Feasible Assembly Projection.}
Unconstrained network estimates must be mapped onto a buildable physical configuration before entering downstream planners. Known total mass $m$ is restored directly, and predicted friction is bounded within valid material limits via $\mu_t^* = \mathrm{clip}(\hat{\mu}_t, \mu_{\min}, \mu_{\max})$. As shown in Figure~\ref{fig:method_pipeline}c, the predicted center of mass $\hat{\mathbf{c}}_t$ is converted into a counterweight position $\mathbf{w}_t$, projected onto the cavity $\mathcal{W}$, and reconstructed as
\begin{equation}
\begin{aligned}
\mathbf{w}_t &= \frac{m\hat{\mathbf{c}}_t - m_b \mathbf{c}_b}{m_w}, \qquad \mathbf{w}_t^* = \Pi_{\mathcal{W}}(\mathbf{w}_t),\\
\mathbf{c}_t^* &= \frac{m_b \mathbf{c}_b + m_w \mathbf{w}_t^*}{m},
\end{aligned}
\end{equation}
where $\mathbf{c}_b$ is the base block center of mass and $\Pi_{\mathcal{W}}$ projects onto the assembly domain $\mathcal{W}$ defined by public geometry. Rotational inertia $I_{zz}$ is then computed analytically from mass and assembled geometry without separate learning. Because unconstrained predictions can place the counterweight outside the object boundary, this projection guarantees that every output state corresponds to a physically buildable configuration inside the cavity. Whenever an estimate exceeds the valid region, the logged projection residual $\|\mathbf{w}_t - \mathbf{w}_t^*\|_2$ records how far it is pulled back for runtime auditing. To keep the downstream state interface compact, predicted variances are retained only for log-normal friction decoding and auditing, while the deterministic four-scalar vector $b_t$ is delivered to downstream consumers.

\paragraph{Active Probing.}
When an episode begins without prior interaction history, static visual observations cannot disambiguate hidden mass offsets or base friction. Under active probing, the robot executes a dedicated short probing push before task planning to excite initial contact residuals and populate valid events in the prefix. Under passive evaluation without probing, identification starts from the fixed geometric prior and updates $b_t$ online only after task-driven interactions produce observable motion.

\subsection{Planning and Online Updates}

\paragraph{Downstream Consumers.} The projected state $b_t$ supports multiple downstream consumers shown in Figure~\ref{fig:method_pipeline}d. For the MPC planner, $b_t$ parameterizes an assumed dynamical model alongside public geometric states $(s_t, r_t, g_t)$, while the true physical environment remains unchanged. The controller structure, candidate library, safety checks, and stopping criteria remain strictly fixed. Specifically, the physical state alters two MPC components, namely the contact lines generated around $\mathbf{c}_t^*$ and the quasi-static rollout dynamics parameterized by $b_t$ and analytically derived $I_{zz}$. Following planar pushing mechanics~\cite{lynch1996stable,bui2026pushanything}, the MPC evaluates candidate pushes under this assumed model and selects action $a_t^*$ maximizing predicted target IoU overlap. For agentic systems and VLM backends, the physical state $b_t$ is serialized into text and appended directly to the current observation. Similarly, VLA and WAM policies receive serialized $b_t$ appended to the language instruction alongside the RGB image $I_t$, with cross-embodiment evaluations detailed in the supplementary material.

\paragraph{Online Updates.} Executing $a_t^*$ produces a new observation $o_{t+1}$, which appends a new event to the history prefix before the next decision step. Online adaptation simply recomputes $b_{t+1}$ from scratch over the expanded prefix with frozen network weights, using no online training, recurrent hidden states, or Bayesian filtering. This stateless recomputation updates $b_{t+1}$ after every physical interaction across MPC, agentic systems, and vision-language policies under the shared consumer contract. Across all consumers, physical estimation operates strictly on public observations and interaction histories while hidden dynamical ground truth remains inaccessible.
\begin{figure}[t]
    \centering
    \includegraphics[width=0.9\linewidth]{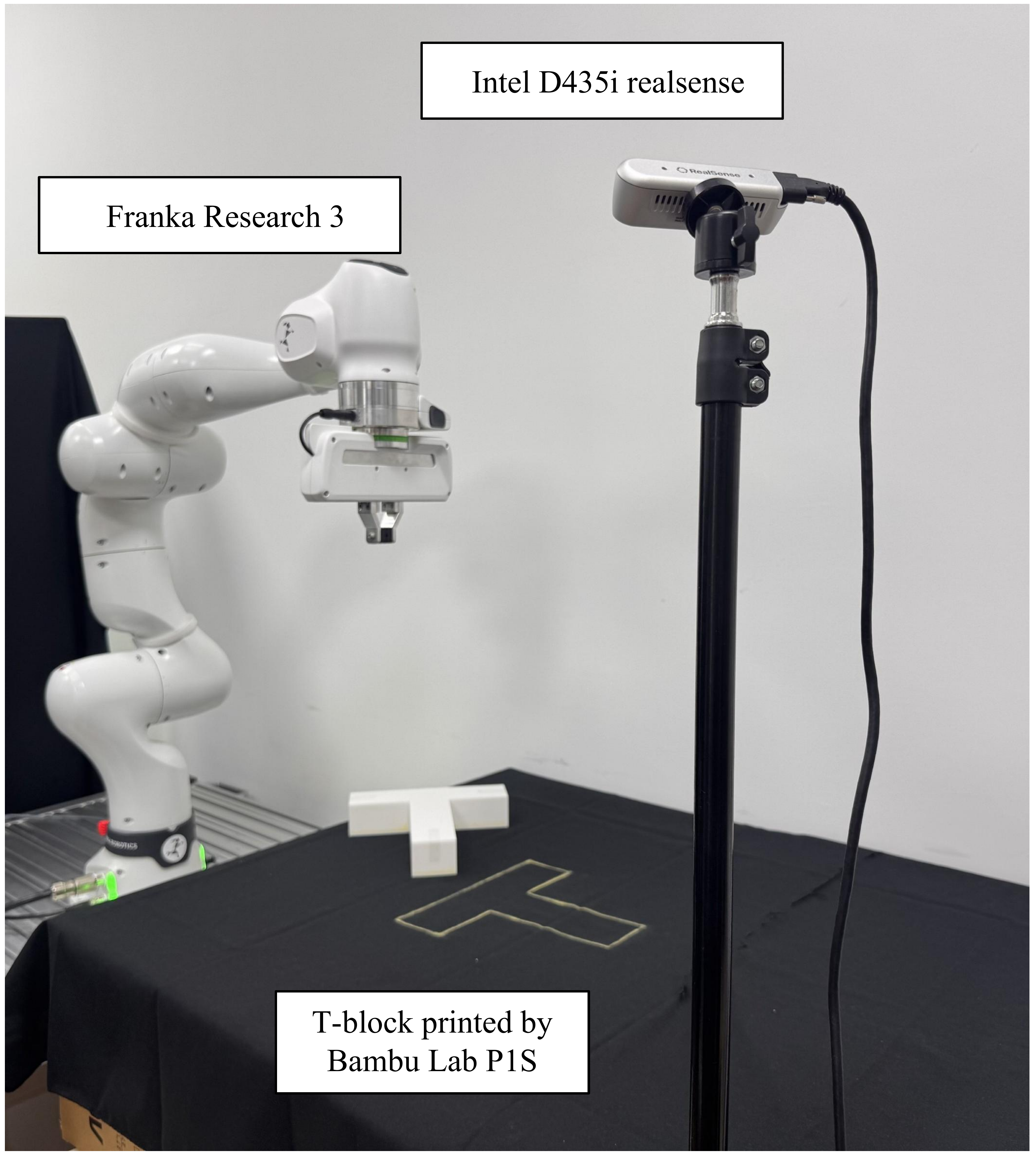}
    \caption{Real-world hardware setup on the Franka Research 3 platform. The manipulator is equipped with a gripper-mounted pushing tool above a black cloth tabletop that provides a consistent sliding surface. An elevated Intel RealSense D435i camera on a vertical stand monitors the workspace, where a T-block printed on a Bambu Lab P1S is pushed toward the yellow target outline.}
    \label{fig:hardware_setup}
\end{figure}

\newcommand{\gain}[1]{{\tiny\,(#1)}}
\newcommand{\nogain}{\phantom{{\tiny\,(+0.00)}}}
\newcommand{\pos}[1]{{\tiny\,\textcolor{green!55!black}{\textbf{(#1)}}}}
\newcommand{\loss}[1]{{\tiny\,\textcolor{red!75!black}{\textbf{(#1)}}}}

\begin{table*}[!t]
\centering
\caption{Main paired simulation results on VIP-Bench. Intersection over union (IoU) and intersection over object area (IoP) are reported as percentages, terminal translation error (Err.) in millimeters, and yaw error (Yaw) in degrees. Success rate (SR) is reported as a percentage over 15 episodes per suite. All MPC variants use single-step planning. Parenthesized values show changes over each baseline without AP-SysID (green for gains, red for losses), while OraclePrior serves as a privileged reference.}
\label{tab_sim_main}
\scriptsize
\setlength{\tabcolsep}{2pt}
\begin{tabularx}{\textwidth}{l*{10}{>{\centering\arraybackslash}X}}
\toprule
 & \multicolumn{5}{c}{T-Vis} & \multicolumn{5}{c}{T-Hid} \\
\cmidrule(lr){2-6}\cmidrule(lr){7-11}
Method & IoU$\uparrow$\nogain & IoP$\uparrow$\nogain & Err.$\downarrow$\nogain & Yaw$\downarrow$\nogain & SR$\uparrow$\nogain & IoU$\uparrow$\nogain & IoP$\uparrow$\nogain & Err.$\downarrow$\nogain & Yaw$\downarrow$\nogain & SR$\uparrow$\nogain \\
\midrule
\rowcolor{gray!10}
MPC + OraclePrior & 62.34\nogain & 73.28\nogain & 18.03\nogain & 12.54\nogain & 40.0\nogain & 60.12\nogain & 70.36\nogain & 22.86\nogain & 9.78\nogain & 46.7\nogain \\
MPC + FixedPrior & 36.64\nogain & 49.60\nogain & 38.24\nogain & 18.18\nogain & 0.0\nogain & 34.29\nogain & 47.34\nogain & 42.61\nogain & 17.94\nogain & 0.0\nogain \\
MPC + \textbf{AP-SysID} & 47.03\pos{+10.39} & 62.22\pos{+12.62} & 17.51\pos{-20.73} & 18.08\pos{-0.10} & 6.7\pos{+6.7} & 44.74\pos{+10.45} & 59.52\pos{+12.18} & 21.71\pos{-20.90} & 20.85\loss{+2.91} & 6.7\pos{+6.7} \\
\midrule
PyRUA-Lean & 50.56\nogain & 63.92\nogain & 29.49\nogain & 8.84\nogain & 13.3\nogain & 42.87\nogain & 58.12\nogain & 30.30\nogain & 13.34\nogain & 0.0\nogain \\
PyRUA-Lean +\textbf{ AP-SysID} & 57.85\pos{+7.29} & 71.44\pos{+7.52} & 19.09\pos{-10.40} & 7.10\pos{-1.74} & 20.0\pos{+6.7} & 52.09\pos{+9.22} & 63.09\pos{+4.97} & 35.40\loss{+5.10} & 7.40\pos{-5.94} & 6.7\pos{+6.7} \\
\midrule
PhyAgentOS & 58.30\nogain & 69.56\nogain & 29.34\nogain & 5.43\nogain & 20.0\nogain & 59.16\nogain & 72.99\nogain & 18.28\nogain & 6.05\nogain & 13.3\nogain \\
PhyAgentOS +\textbf{ AP-SysID} & 57.89\loss{-0.41} & 70.58\pos{+1.02} & 16.97\pos{-12.37} & 10.54\loss{+5.11} & 6.7\loss{-13.3} & 64.86\pos{+5.70} & 75.82\pos{+2.83} & 18.60\loss{+0.32} & 7.44\loss{+1.39} & 20.0\pos{+6.7} \\
\bottomrule
\end{tabularx}
\vspace{-10pt}
\end{table*}

\begin{table*}[!h]
\centering
\scriptsize
\caption{FixedPrior versus AP-SysID with the same MPC planner under random and fixed-location settings. IoU and IoP are reported in percentages, translation error (Err.) in millimeters, and yaw error (Yaw) in degrees. SR is reported as a percentage, and $\Delta$IoU denotes gains over FixedPrior in percentage points.}
\vspace{-10pt}
\label{tab_sim_stats}
\begin{tabularx}{\textwidth}{ll*{6}{>{\centering\arraybackslash}X}}
\toprule
Setting & Method & IoU$\uparrow$\nogain & IoP$\uparrow$\nogain & Err.$\downarrow$\nogain & Yaw$\downarrow$\nogain & SR$\uparrow$\nogain \\
\midrule
T-Vis (Random, 30 ep.) & FixedPrior & 36.78\nogain & 50.07\nogain & 38.16\nogain & 29.99\nogain & 6.7\nogain \\
T-Vis (Random, 30 ep.) & \textbf{AP-SysID} & 42.57\pos{+5.79} & 56.36\pos{+6.29} & 27.53\pos{-10.63} & 25.68\pos{-4.31} & 3.3\loss{-3.4} \\
\midrule
T-Hid (Random, 30 ep.) & FixedPrior & 38.56\nogain & 51.93\nogain & 35.89\nogain & 31.29\nogain & 10.0\nogain \\
T-Hid (Random, 30 ep.) & \textbf{AP-SysID} & 43.10\pos{+4.54} & 56.34\pos{+4.41} & 28.32\pos{-7.57} & 26.52\pos{-4.77} & 10.0\pos{+0.0} \\
\midrule
T-Vis (Fixed, 15 ep.) & FixedPrior & 31.57\nogain & 44.56\nogain & 42.03\nogain & 21.76\nogain & 0.0\nogain \\
T-Vis (Fixed, 15 ep.) & \textbf{AP-SysID} & 41.80\pos{+10.23} & 56.71\pos{+12.15} & 21.17\pos{-20.86} & 24.43\loss{+2.67} & 6.7\pos{+6.7} \\
\midrule
T-Hid (Fixed, 15 ep.) & FixedPrior & 31.73\nogain & 45.02\nogain & 44.26\nogain & 19.35\nogain & 0.0\nogain \\
T-Hid (Fixed, 15 ep.) & \textbf{AP-SysID} & 40.17\pos{+8.44} & 55.05\pos{+10.03} & 19.79\pos{-24.47} & 25.16\loss{+5.81} & 6.7\pos{+6.7} \\
\bottomrule
\end{tabularx}
\end{table*}

\section{Experiments}

\subsection{VIP-Bench and Evaluation Protocol}

\paragraph{Paired Task Construction.}
VIP-Bench converts visually consistent yet physically distinct pushing challenges into paired evaluation tasks. The benchmark models a 265 g T-shaped block with outer dimensions of 200 by 200 by 40 mm, a 50 mm bar width, and a 17,500 mm$^2$ planar area. It combines a 140 g base with a 125 g top-mounted counterweight measuring 30 by 30 by 15 mm, altering inertia without adding collision geometry. Two paired suites, T-Vis and T-Hid, share identical scenes, poses, targets, and physics while differing solely in whether the counterweight is visually rendered. Thus, T-Vis serves as a pipeline reference whereas T-Hid isolates hidden dynamics without sampling variance. Physical identity is uniquely defined by the counterweight center sampled uniformly by area within the valid T-shaped domain. Across episodes, total mass stays fixed, tool-object friction equals 0.40, and table-object friction is sampled from 250 discrete values in $[0.30, 0.70]$ as execution noise.

\paragraph{Simulation and Execution Protocols.}
The simulated tabletop measures 0.70 by 0.70 m at a height of 0.30 m. Initial object poses are randomized within $x \in [0.42, 0.56]$ m, $y \in [-0.03, 0.03]$ m, and $[-\pi, \pi)$ yaw. Target poses apply 0.10 to 0.22 m translations and rotations up to $60^\circ$, evaluated on a single target from a shared scene list. Physics simulation runs on MuJoCo 3.3.7 using a 1 ms step, the implicitfast integrator, and an elliptic cone contact model with condim set to 3. An FR3 arm runs under 10 ms Cartesian impedance control with 10 by 7 action chunks at 0.25 s intervals, capped at 15 mm steps and 0.10 m/s peak speed. Visual inputs use 320 by 320 RGB images at 10 Hz, and each episode allows 90 s and up to 20 high-level steps before returning to a home pose. In random mode, 30 paired episodes with randomized parameters are executed per suite, representing 30 paired runs rather than 30 independent physical identities. In fixed-location mode, counterweights are placed at the leftmost, rightmost, and bottom extremes for 5 episodes each to inspect severe eccentricity trends. In these simulations, PyRUA-Lean and PhyAgentOS use DeepSeek V4.1 Flash as their backbone.

\paragraph{Metrics and Success Criteria.}
We report mean terminal IoU and IoP as percentages, together with mean terminal planar translation error (Err., in millimeters) and yaw error (Yaw, in degrees). These continuous metrics quantify the degree of object$\times$target alignment, distinguishing partial progress even when the success criteria are not met. For the T-block tasks, an episode is successful only if the terminal translation and yaw errors are at most 7 mm and $7^\circ$, respectively, the maximum object lift remains below 10 mm, and the robot returns to the predefined home pose. SR is the percentage of evaluated episodes that satisfy all success criteria.

\paragraph{Real-Robot Setup.}
As shown in Figure~\ref{fig:hardware_setup}, Real-robot evaluation uses an FR3 arm and a 140 g 3D-printed T-block base carrying a 125 g counterweight, giving a total mass of 265 g. Initial positions lie within a $200 \times 30$ mm region, with initial yaw bounded within $\pm 5^\circ$. Each trial allows up to five pushes and terminates early when the pose thresholds are met. Terminal overlap and pose errors are measured from manually annotated overhead images, with occluded contours completed using the known object geometry. Err. measures the planar distance between the object and target geometric centers, while SR is computed from execution logs. The real-robot VLM policy uses Claude-Opus 5.5,
both with and without AP-SysID.

\subsection{Implementation and Baselines}

\paragraph{Training and Sim-to-Real Adaptation.}
AP-SysID uses lightweight MLP-based estimators with fewer
than 60K parameters in both simulation and real-world
experiments.
For sim-to-real adaptation, the simulation-pretrained
real-robot estimator is fine-tuned for 2,000 gradient
updates using only 23 real-world interaction responses
from 10 training trajectories, together with simulation
replay.
Network weights remain frozen during deployment, while
successive interactions update the physical estimates
provided to downstream planners.
Further implementation and training details are provided
in the supplementary material.

\paragraph{Baselines and State Variants.}
We evaluate AP-SysID with MPC, PyRUA-Lean, and PhyAgentOS in simulation, and with MPC, a zero-shot VLM policy, and PhyAgentOS on hardware. MPC comparisons use the same planner with different physical-state inputs: FixedPrior holds nominal friction and center-of-mass parameters fixed throughout each episode, whereas AP-SysID updates these estimates from interaction history with frozen network weights. OraclePrior supplies ground-truth physical parameters to MPC as a privileged reference and is labeled Oracle in the hardware experiments. PyRUA-Lean, PhyAgentOS, and the VLM policy are compared with and without AP-SysID to assess its contribution across downstream systems. We additionally evaluate frozen vision-language-action (VLA) and world action models (WAMs) under zero-shot cross-embodiment transfer; detailed settings and results are provided in the supplementary material.

\subsection{Main Simulation Results}

\begin{table}[!ht]
\centering
\caption{Ground-truth physics versus fixed priors on FR3. Position denotes left/right counterweight placement, which shifts the object's center of mass (CoM). All methods use MPC, with five trials per row. IoU and IoP are reported in percentages, Err. in millimeters, Yaw in degrees, and SR in percentages. SR is evaluated from a side-view RealSense D435i camera based on task-level placement criteria, whereas IoU, IoP, Err., and Yaw are computed from post-execution top-down images, accounting for minor residual errors such as 7.1\,mm at 100.0\% SR.}
\vspace{-4pt}
\label{tab_real_oracle}
\footnotesize
\setlength{\tabcolsep}{3pt}
\renewcommand{\arraystretch}{1.12}
\begin{tabularx}{\columnwidth}{@{}ll*{5}{>{\centering\arraybackslash}X}@{}}
\toprule
Position & Method & IoU $\uparrow$ & IoP $\uparrow$ & Err. $\downarrow$ & Yaw $\downarrow$ & SR $\uparrow$ \\
\midrule
\multirow{2}{*}{Left} & Oracle & 73.6 & 81.3 & \underline{7.1} & 3.1 & 100.0 \\
 & FixedPrior & 16.0 & 25.6 & 109.4 & 47.8 & 0.0 \\
\midrule
\multirow{2}{*}{Right} & Oracle & 68.4 & 77.0 & 12.9 & 3.6 & 80.0 \\
 & FixedPrior & 58.8 & 69.5 & 15.4 & 13.9 & 40.0 \\
\bottomrule
\end{tabularx}
\vspace{-10pt}
\end{table}

\begin{table}[!h]
\centering
\caption{Real-robot transfer with the counterweight on the right, with three trials per row. IoU and IoP are reported in percentages, Err. in millimeters, Yaw in degrees, and SR in percentages. SysID omits the 20\,mm active probing push used by AP-SysID. Parenthesized values show changes over each baseline without SysID or AP-SysID (green for gains, red for losses).}
\label{tab_real_transfer}
\scriptsize
\setlength{\tabcolsep}{1pt}
\begin{tabularx}{\columnwidth}{>{\raggedright\arraybackslash}p{72pt}*{5}{>{\centering\arraybackslash}X}}
\toprule
Method & IoU$\uparrow$ & IoP$\uparrow$ & Err.$\downarrow$ & Yaw$\downarrow$ & SR$\uparrow$ \\
\midrule
MPC + FixedPrior & 38.3 & 50.2 & 59.7 & 15.4 & 33.3 \\
MPC + SysID & 56.0\pos{+17.7} & 68.5\pos{+18.3} & 14.5\pos{-45.2} & 13.7\pos{-1.7} & 66.7\pos{+33.4} \\
\rowcolor{red!8}
MPC + \textbf{AP-SysID} & 74.6\pos{+36.3} & 83.3\pos{+33.1} & 6.5\pos{-53.2} & 5.7\pos{-9.7} & 100.0\pos{+66.7} \\
\midrule
VLM zero-shot & 24.7 & 38.2 & 40.7 & 30.2 & 0.0 \\
\rowcolor{red!8}
VLM + \textbf{AP-SysID} & 31.2\pos{+6.5} & 45.4\pos{+7.2} & 30.7\pos{-10.0} & 27.4\pos{-2.8} & 0.0\pos{+0.0} \\
\midrule
PhyAgentOS & 31.8 & 46.5 & 33.1 & 24.6 & 0.0 \\
\rowcolor{red!8}
PhyAgentOS+\textbf{AP-SysID} & 56.9\pos{+25.1} & 69.0\pos{+22.5} & 12.4\pos{-20.7} & 9.9\pos{-14.7} & 66.7\pos{+66.7} \\
\bottomrule
\end{tabularx}
\vspace{-10pt}
\end{table}

Table~\ref{tab_sim_main} compares MPC and embodied agents
with and without AP-SysID over 15 episodes per suite.
With the same single-step MPC planner, AP-SysID improves
mean IoU over FixedPrior by 10.39 and 10.45 percentage
points on T-Vis and T-Hid, respectively.
Mean translation error decreases from 38.24 to 17.51 mm
on T-Vis and from 42.61 to 21.71 mm on T-Hid.
These improvements raise SR from 0.0\% to 6.7\% in both suites.

PyRUA-Lean gains 7.29 and 9.22 percentage points in IoU
on T-Vis and T-Hid, respectively, with lower yaw errors
and a 6.7-percentage-point increase in SR in each suite.
For PhyAgentOS, AP-SysID improves T-Hid IoU from
59.16\% to 64.86\% and SR from 13.3\% to 20.0\%.
On T-Vis, IoU changes little (58.30\% to 57.89\%),
while SR decreases from 20.0\% to 6.7\% despite lower
translation error.

\begin{table*}[!t]
\centering
\caption{Estimator backbone and TCP-velocity ablations with matched training data, 8,000 updates, and the same single-step MPC. TCP vel. denotes explicit tool center point velocity; all variants exclude force and visual counterweight features. IoU and IoP are percentages, translation error (Err.) is in millimeters, and yaw error (Yaw) is in degrees; SR is reported as a percentage. Shading marks AP-SysID; bold marks the best result per setting and suite. Parenthesized values show changes of removing TCP vel. (\texttt{$\times$}) relative to keeping it (\checkmark), with green for gains and red for losses.}
\label{tab_ablation}
\scriptsize
\setlength{\tabcolsep}{1.5pt}
\renewcommand{\arraystretch}{1.06}
\begin{tabularx}{\textwidth}{>{\raggedright\arraybackslash}p{68pt}>{\centering\arraybackslash}p{24pt}*{10}{>{\centering\arraybackslash}X}}
\toprule
& TCP & \multicolumn{5}{c}{T-Vis} & \multicolumn{5}{c}{T-Hid} \\
\cmidrule(lr){3-7} \cmidrule(lr){8-12}
Backbone & vel. & IoU$\uparrow$\nogain & IoP$\uparrow$\nogain & Err.$\downarrow$\nogain & Yaw$\downarrow$\nogain & SR$\uparrow$\nogain & IoU$\uparrow$\nogain & IoP$\uparrow$\nogain & Err.$\downarrow$\nogain & Yaw$\downarrow$\nogain & SR$\uparrow$\nogain \\
\midrule
\multicolumn{12}{l}{\textbf{(a) Random} \quad 30 episodes per suite} \\
\addlinespace[2pt]
GRU-H30 & \checkmark & 35.73\nogain & 49.40\nogain & 34.52\nogain & 25.53\nogain & 3.3\nogain & 34.17\nogain & 47.75\nogain & 36.45\nogain & 26.08\nogain & 3.3\nogain \\
GRU-H30 & $\times$ & 38.06\pos{+2.33} & 51.67\pos{+2.27} & 33.34\pos{-1.18} & 26.43\loss{+0.90} & 3.3\pos{+0.0} & 39.33\pos{+5.16} & 52.89\pos{+5.14} & 32.93\pos{-3.52} & \textbf{24.46}\pos{-1.62} & 3.3\pos{+0.0} \\
\addlinespace[2pt]
Transformer-H30 & \checkmark & 34.89\nogain & 48.65\nogain & 37.69\nogain & 26.58\nogain & 3.3\nogain & 40.98\nogain & 53.69\nogain & 32.86\nogain & 24.79\nogain & \textbf{13.3}\nogain \\
Transformer-H30 & $\times$ & 40.76\pos{+5.87} & 54.23\pos{+5.58} & 30.60\pos{-7.09} & \textbf{24.60}\pos{-1.98} & \textbf{10.0}\pos{+6.7} & 39.59\loss{-1.39} & 52.70\loss{-0.99} & 31.77\pos{-1.09} & 26.63\loss{+1.84} & 6.7\loss{-6.6} \\
\addlinespace[2pt]
GRU-full & \checkmark & 37.96\nogain & 51.30\nogain & 33.97\nogain & 25.86\nogain & 6.7\nogain & 38.07\nogain & 51.02\nogain & 36.33\nogain & 25.23\nogain & 6.7\nogain \\
GRU-full & $\times$ & 41.10\pos{+3.14} & 54.56\pos{+3.26} & 32.00\pos{-1.97} & 25.42\pos{-0.44} & 6.7\pos{+0.0} & 41.46\pos{+3.39} & 55.22\pos{+4.20} & 30.00\pos{-6.33} & 24.62\pos{-0.61} & 3.3\loss{-3.4} \\
MLP & \checkmark & 40.58\nogain & 54.17\nogain & 31.72\nogain & 25.62\nogain & 3.3\nogain & 40.71\nogain & 53.96\nogain & 32.94\nogain & 26.06\nogain & 6.7\nogain \\
\rowcolor{red!8}
\textbf{MLP (AP-SysID)} & $\times$ & \textbf{42.57}\pos{+1.99} & \textbf{56.36}\pos{+2.19} & \textbf{27.53}\pos{-4.19} & 25.68\loss{+0.06} & 3.3\pos{+0.0} & \textbf{43.10}\pos{+2.39} & \textbf{56.34}\pos{+2.38} & \textbf{28.32}\pos{-4.62} & 26.52\loss{+0.46} & 10.0\pos{+3.3} \\
\addlinespace[2pt]
\midrule
\multicolumn{12}{l}{\textbf{(b) Fixed} \quad 15 episodes per suite} \\
\addlinespace[2pt]
GRU-H30 & \checkmark & 44.39\nogain & 59.15\nogain & 18.86\nogain & 21.98\nogain & 6.7\nogain & 41.55\nogain & 57.46\nogain & 19.37\nogain & 21.26\nogain & 0.0\nogain \\
GRU-H30 & $\times$ & 43.89\loss{-0.50} & 58.20\loss{-0.95} & \textbf{17.90}\pos{-0.96} & 22.61\loss{+0.63} & \textbf{13.3}\pos{+6.6} & 44.89\pos{+3.34} & 59.40\pos{+1.94} & 17.30\pos{-2.07} & 21.83\loss{+0.57} & \textbf{13.3}\pos{+13.3} \\
\addlinespace[2pt]
Transformer-H30 & \checkmark & 42.29\nogain & 57.69\nogain & 23.05\nogain & \textbf{21.85}\nogain & 6.7\nogain & 41.15\nogain & 56.85\nogain & 22.99\nogain & \textbf{20.89}\nogain & 6.7\nogain \\
Transformer-H30 & $\times$ & 41.07\loss{-1.22} & 56.46\loss{-1.23} & 19.26\pos{-3.79} & 24.66\loss{+2.81} & 6.7\pos{+0.0} & 39.62\loss{-1.53} & 54.67\loss{-2.18} & 22.23\pos{-0.76} & 25.75\loss{+4.86} & 6.7\pos{+0.0} \\
\addlinespace[2pt]
GRU-full & \checkmark & 42.65\nogain & 57.33\nogain & 20.77\nogain & 23.02\nogain & 6.7\nogain & 44.29\nogain & 58.81\nogain & 20.26\nogain & 22.76\nogain & 6.7\nogain \\
GRU-full & $\times$ & \textbf{45.25}\pos{+2.60} & \textbf{59.52}\pos{+2.19} & 19.32\pos{-1.45} & 23.31\loss{+0.29} & \textbf{13.3}\pos{+6.6} & \textbf{46.58}\pos{+2.29} & \textbf{60.60}\pos{+1.79} & \textbf{16.46}\pos{-3.80} & 22.03\pos{-0.73} & \textbf{13.3}\pos{+6.6} \\
MLP & \checkmark & 41.87\nogain & 56.88\nogain & 22.42\nogain & 24.70\nogain & 0.0\nogain & 42.47\nogain & 57.98\nogain & 19.97\nogain & 21.62\nogain & 0.0\nogain \\
\rowcolor{red!8}
\textbf{MLP (AP-SysID)} & $\times$ & 41.80\loss{-0.07} & 56.71\loss{-0.17} & 21.17\pos{-1.25} & 24.43\pos{-0.27} & 6.7\pos{+6.7} & 40.17\loss{-2.30} & 55.05\loss{-2.93} & 19.79\pos{-0.18} & 25.16\loss{+3.54} & 6.7\pos{+6.7} \\
\addlinespace[2pt]
\bottomrule
\end{tabularx}
\vspace{-10pt}
\end{table*}

Table~\ref{tab_sim_stats} compares AP-SysID and FixedPrior
using the same MPC planner under random and fixed-location
settings.
In the 30-episode random setting, AP-SysID improves IoU
by 5.79 and 4.54 percentage points on T-Vis and T-Hid,
respectively.
The corresponding gains in the 15-episode fixed-location
setting are 10.23 and 8.44 points.
Mean translation error decreases in all four settings.
SR changes from 6.7\% to 3.3\% on random T-Vis,
remains at 10.0\% on random T-Hid, and increases from
0.0\% to 6.7\% in both fixed-location suites.
These results show consistent improvements in mean
overlap and translation accuracy.

We additionally evaluate VLA and WAM models as supplementary
downstream systems under zero-shot cross-embodiment transfer.
Detailed settings and results are provided in the supplementary
material.

\subsection{Real-World Hardware Transfer}

Table~\ref{tab_real_oracle} validates physical ambiguity on the physical FR3 platform across five trials per side. Under left counterweight placement, Oracle + MPC achieves 100.0\% SR and 73.6\% IoU with 7.1 mm center error. Conversely, FixedPrior + MPC fails completely at 0.0\% SR and 16.0\% IoU, accumulating 109.4 mm center error and $47.8^\circ$ yaw error. Under right counterweight placement, the gap narrows to 80.0\% versus 40.0\% SR. This contrast confirms that hidden dynamics critically govern real pushing accuracy and depend strongly on the relative geometry between mass offset and goal direction.

Table~\ref{tab_real_transfer} demonstrates the effectiveness
of AP-SysID on real hardware after lightweight sim-to-real
adaptation, with three trials per configuration.
With MPC, SysID increases IoU from 38.3\% to 56.0\%
and SR from 33.3\% to 66.7\%.
Adding the 20\,mm probing push further raises IoU to
74.6\% and achieves 100.0\% SR, while reducing
translation error from 14.5 to 6.5\,mm.
AP-SysID also improves PhyAgentOS, increasing IoU from
31.8\% to 56.9\% and SR from 0.0\% to 66.7\%.
For the VLM policy, IoU increases from 24.7\% to 31.2\%.
These results validate the practical value of
interaction-based physical identification beyond simulation
and demonstrate AP-SysID as a plug-in physical estimation
module that improves manipulation performance across
multiple downstream systems after limited real-world
fine-tuning.

\subsection{Estimator Backbone and Input Ablations}

Table~\ref{tab_ablation} examines two design choices:
the estimator backbone and the inclusion of explicit
tool center point (TCP) velocity.
We compare an MLP, a GRU and a Transformer operating
on the most recent 30 interaction events (H30), and
a GRU processing the full available interaction history
(GRU-full).
Each backbone is evaluated with and without explicit
TCP velocity, yielding eight configurations.
The input ablation removes only the explicit velocity
features while retaining the remaining observation and
interaction features defined in the method section;
force and visual counterweight features are excluded
from all configurations.
All variants use matched training data, sampling schedules,
8,000 gradient updates, and the same single-step MPC
planner.
The highlighted MLP without explicit TCP velocity is
the AP-SysID configuration used in these simulation
comparisons.
Evaluation covers both random scenes and fixed-location
counterweight settings on T-Vis and T-Hid.

Under random-scene evaluation, the MLP without explicit
TCP velocity achieves the highest mean IoU and IoP,
together with the lowest mean translation error,
in both suites.
Its IoU reaches 42.57\% on T-Vis and 43.10\% on T-Hid,
exceeding the corresponding velocity-inclusive MLP
by 1.99 and 2.39 percentage points.
Translation error also decreases from 31.72 to 27.53 mm
and from 32.94 to 28.32 mm, respectively.
The compact MLP without explicit TCP velocity achieves
the highest mean IoU among the evaluated backbones
in both random-scene suites. These results support
its use as a lightweight estimator for the AP-SysID
pipeline.
Additional ablations are reported
in the supplementary material.

\section{Conclusion}
We presented AP-SysID, a lightweight plug-in module that
decouples physical identification from downstream action
planning. Following an interact, identify, and plan
principle, it estimates friction and planar center of mass
from interaction history and projects these estimates onto
a feasible assembly domain. The resulting explicit physical
state is updated after interactions while network weights
remain frozen during deployment. This design allows
downstream planners and policies to incorporate
interaction-derived physical information through a shared
state interface.

We introduced VIP-Bench for controlled evaluation of
manipulation under physical ambiguity. Its paired T-Vis
and T-Hid conditions share scenes, initial poses, targets,
and physical parameters while varying counterweight
visibility. Experiments demonstrate the utility of AP-SysID
across MPC and agentic systems. After adaptation using only
23 real-world interaction responses and simulation replay,
AP-SysID also improves mean terminal overlap across
MPC, PhyAgentOS, and a VLM policy on physical hardware.
Together, these results support explicit, online-updatable
physical state as a reusable interface between physical
identification and downstream manipulation, with VIP-Bench
providing a controlled testbed for evaluating its utility.



{
    \small
    \bibliographystyle{ieeenat_fullname}
    \bibliography{main}
}

\ifdefined\phyidsupplementloaded
  \expandafter 
\fi
\let\phyidsupplementloaded\relax

\clearpage
\onecolumn
\setcounter{page}{1}
{\ifdefined\nolinenumbers\nolinenumbers\fi
\centering\Large
\textbf{\thetitle}\\[0.5em]
Supplementary Material\par}
\vspace{4pt}
\appendix
\renewcommand{\thetable}{S\arabic{table}}
\setcounter{table}{0}
\renewcommand{\thefigure}{S\arabic{figure}}
\setcounter{figure}{0}
\renewcommand{\theHtable}{S\arabic{table}}
\renewcommand{\theHfigure}{S\arabic{figure}}
\setcounter{topnumber}{4}
\setcounter{bottomnumber}{4}
\setcounter{totalnumber}{8}
\setcounter{dbltopnumber}{4}
\renewcommand{\topfraction}{0.95}
\renewcommand{\bottomfraction}{0.95}
\renewcommand{\textfraction}{0.05}
\renewcommand{\floatpagefraction}{0.85}
\renewcommand{\dbltopfraction}{0.95}
\renewcommand{\dblfloatpagefraction}{0.85}

\newlength{\supplementparindent}
\setlength{\supplementparindent}{\parindent}
\makeatletter
\newenvironment{supplementlinenumbers}[1]{%
  \setlength{\parindent}{\supplementparindent}%
  \ifdefined\internallinenumbers
    \let\c@runninglinenumber\c@linenumber
    \internallinenumbers
    #1%
    \let\printSupplementLineNumber\makeLineNumber
    \def\makeLineNumber{%
      \logtheLineNumber
      \advance\c@linenumber\@ne
      \printSupplementLineNumber}%
  \fi
}{\par}
\makeatother

\begingroup
\raggedbottom
\ifdefined\nolinenumbers\nolinenumbers\fi
\noindent\begin{minipage}[t]{\dimexpr(\textwidth-\columnsep)/2\relax}
\vspace{0pt}
\setlength{\baselineskip}{11pt}
\begin{supplementlinenumbers}{\leftlinenumbers}
\section{Interaction Event Representation}
\label{sec_suppl_events}

As described in Section~3.2 of the main paper, the physical estimator encodes interaction history into a fixed-length event sequence at each decision step. Every delivered observation is encoded into a 12-dimensional interaction event $e_k$. The most recent $T=30$ events are left-padded with \textit{Pad} vectors and flattened into a $12T$-dimensional input to the multilayer perceptron. Table~\ref{tab_s1} summarizes the 12 dimensions and their missingness handling rules, using descriptive names aligned with the four signal groups introduced in Section~3.2.

\paragraph{Positions and Displacements.}
The first two dimensions record the planar TCP position relative to the object origin in the object frame. The next three dimensions correspond to the object pose displacement $\Delta s$ in the main paper, comprising two planar translation components and the yaw change wrapped to $[-\pi,\pi)$. Object displacement is an interval quantity computed between adjacent valid observation endpoints rather than an instantaneous velocity.

\paragraph{Timing Metadata.}
Timing features include the event interval, response duration, and image age. The event interval measures the time difference between consecutive delivered events and is set to zero at the initial event. Response duration records the elapsed time between consecutive valid and distinct RGB capture endpoints, preserving
\end{supplementlinenumbers}
\end{minipage}\hfill%
\begin{minipage}[t]{\dimexpr(\textwidth-\columnsep)/2\relax}
\vspace{0pt}
\setlength{\baselineskip}{11pt}
\begin{supplementlinenumbers}{\rightlinenumbers}
\noindent the true time span when intermediate frames are dropped. Image age equals the delivery timestamp minus the capture timestamp of the corresponding RGB frame.

\paragraph{Validity and Missing Data.}
Dimensions 8 to 11 are four binary flags indicating whether a new valid RGB frame has arrived, whether the RGB object pose is valid, whether TCP data is available, and whether the object frame is valid. The sequence distinguishes three cases (\textit{Miss}, \textit{Zero}, and \textit{Pad}). \textit{Miss} denotes a missing observation, so displacements are computed directly across valid endpoints spanning the gap while preserving true elapsed time in the response duration. \textit{Zero} denotes a valid observation with true zero motion, separated from \textit{Miss} through the validity flags. \textit{Pad} denotes left-padding vectors when the history contains fewer than $T$ events and does not represent physical observations.

\paragraph{Normalization and Initialization.}
Continuous features are standardized using means and standard deviations computed solely on the training split. Invalid continuous features are zeroed after normalization, whereas the four binary flags remain 0 or 1. When no robot interaction history is available at the start of an episode, history-dependent fields are zeroed. Whenever the event prefix lacks valid motion observations, the estimator falls back to the fixed geometric prior. Event inputs exclude counterweight appearance, contact forces, and explicit TCP velocities.

\end{supplementlinenumbers}
\end{minipage}\par

\vfill
{\ifdefined\nolinenumbers\nolinenumbers\fi
\noindent\begin{minipage}{\textwidth}
\centering
\captionsetup{skip=6pt}
\captionof{table}{Per-dimension definition of the 12-scalar interaction event $e_k$. Each event combines TCP positions, planar object displacements, timing metadata, and binary validity flags, with missing observations handled according to the specified rules.}
\label{tab_s1}
\scriptsize
\setlength{\tabcolsep}{4pt}
\renewcommand{\arraystretch}{1.12}
\begin{tabularx}{\textwidth}{c l c X X}
\toprule
Index & Dimension & Unit & Definition & Missingness and Validity \\
\midrule
0 & TCP position x & m & Planar tool center point (TCP) x-coordinate relative to the object origin in the object frame & Zeroed when TCP is invalid \\
1 & TCP position y & m & Planar tool center point (TCP) y-coordinate relative to the object origin in the object frame & Zeroed when TCP is invalid \\
2 & Object displacement x & m & Planar object x-displacement between adjacent valid observation endpoints in the object frame & Computed across missing gaps, zeroed after normalization when invalid \\
3 & Object displacement y & m & Planar object y-displacement between adjacent valid observation endpoints in the object frame & Computed across missing gaps, zeroed after normalization when invalid \\
4 & Yaw change & rad & Planar yaw change between adjacent valid observation endpoints, wrapped to $[-\pi,\pi)$ & Computed across missing gaps, zeroed after normalization when invalid \\
5 & Event interval & s & Elapsed time between consecutive delivered events & Zero for the first event \\
6 & Response duration & s & Elapsed time between consecutive valid and distinct RGB capture endpoints & Records true elapsed duration across dropped frames \\
7 & Image age & s & Event delivery timestamp minus the corresponding RGB capture timestamp & Zeroed after normalization without valid RGB \\
8 & New RGB flag & Binary (0/1) & Indicates whether the delivered event contains a new valid RGB frame & Unnormalized binary flag \\
9 & RGB valid flag & Binary (0/1) & Indicates whether the RGB object pose in the current observation is valid & Unnormalized binary flag \\
10 & TCP valid flag & Binary (0/1) & Indicates whether TCP robot state data is available for the current event & Unnormalized binary flag \\
11 & Frame valid flag & Binary (0/1) & Indicates whether the current object coordinate frame is valid and usable & Unnormalized binary flag \\
\bottomrule
\end{tabularx}
\end{minipage}\par}
\newpage

{\ifdefined\nolinenumbers\nolinenumbers\fi
\noindent\begin{minipage}{\textwidth}
\centering
\captionof{table}{Training configurations for simulation pretraining and real-robot adaptation. Both stages share the same three-layer MLP architecture, with all weights frozen during deployment.}
\label{tab_s2}
\footnotesize
\setlength{\tabcolsep}{6pt}
\renewcommand{\arraystretch}{1.80}
\begin{tabularx}{\textwidth}{l X X}
\toprule
Item & Simulation Pretraining & Real-Robot Adaptation \\
\midrule
Dataset & 148 trajectories (101 train, 23 validation, 24 test), with 1,632 events and 1,531 valid response intervals in train & 23 real-world interaction responses from 10 real training trajectories, combined with simulation replay \\
Architecture & Three-layer MLP, $12T$ input ($T=30$), hidden widths 128 and 64, 6 output units, SiLU activations, 54,854 parameters & Same three-layer MLP architecture \\
Optimization & 8,000 AdamW updates, batch size 32, learning rate $10^{-3}$, weight decay $10^{-4}$, gradient clipping 1, FP32 & 2,000 gradient updates initialized from simulation-pretrained weights \\
Checkpoints & Saved at 2,000 and 4,000 steps, deployed at 8,000 steps & Deployed using fine-tuned frozen weights \\
Normalization & Training-split statistics only, invalid continuous features zeroed, binary flags kept at 0/1 & Reuses training-split normalization statistics \\
\bottomrule
\end{tabularx}
\end{minipage}\par}
\medskip
\noindent\begin{minipage}[t]{\dimexpr(\textwidth-\columnsep)/2\relax}
\vspace{0pt}
\begin{supplementlinenumbers}{\leftlinenumbers}
\section{Implementation and Training Details}
\label{sec_suppl_impl}

As detailed in Sections~3.2 and 4.2 of the main paper, AP-SysID uses a compact three-layer MLP for heteroscedastic parameter regression in both simulation and real-robot experiments. Training minimizes an equally weighted three-axis diagonal Gaussian negative log-likelihood (NLL) loss, with predicted log-variances clipped to $[-8, 4]$. Simulation pretraining data is collected from frozen-MPC execution logs on independent scenes using only public observations and ground-truth physical parameters. Table~\ref{tab_s2} summarizes the data splits and optimization settings for both simulation pretraining and real-robot adaptation.

\medskip
The 265\,g T-block simulation dataset contains 148 trajectories: 101 for training, 23 for validation, and 24 for testing. The training split comprises 1,632 interaction events and 1,531 valid response intervals, and all normalization statistics are computed exclusively from this split. For real-robot transfer, the simulation-pretrained weights are fine-tuned using 23 real-world interaction responses from 10 training trajectories together with simulation replay. \textbf{Both simulation pretraining and real-robot adaptation finish before deployment, and all network weights remain frozen at test time.}

\section{VLA and WAM Evaluation}
\label{sec_suppl_vla}

Following Sections~3.3 and 4.2 of the main paper, we evaluate AP-SysID as a plug-in module for existing vision-language-action (VLA) models and world action models (WAMs) under zero-shot cross-embodiment transfer on VIP-Bench. The VLA group includes WALL-OSS-lite, DM0.5, and $\pi_{0.5}$, and the WAM group includes VPP2, Awomo-0.5, and Liber-0 Lite. All policy weights remain frozen during evaluation. Following our shared consumer interface, the projected physical state vector $b_t$ is serialized into text and appended to the language instruction alongside
\end{supplementlinenumbers}
\end{minipage}\hfill%
\begin{minipage}[t]{\dimexpr(\textwidth-\columnsep)/2\relax}
\vspace{0pt}
\begin{supplementlinenumbers}{\rightlinenumbers}
\noindent the RGB image $I_t$. Each policy is evaluated with and without AP-SysID over 15 episodes per condition on both T-Vis and T-Hid, reporting terminal IoP and SR.
\end{supplementlinenumbers}

\medskip
{\ifdefined\nolinenumbers\nolinenumbers\fi
\noindent\begin{minipage}{\linewidth}
\centering
\captionof{table}{Zero-shot cross-embodiment evaluation of frozen VLA and WAM policies with and without AP-SysID. IoP and SR are reported in percentages over 15 episodes per suite. Shading marks policies augmented with AP-SysID.}
\label{tab_s3}
\footnotesize
\setlength{\tabcolsep}{2.25pt}
\renewcommand{\arraystretch}{1.28}
\begin{tabularx}{\linewidth}{l l *{4}{>{\centering\arraybackslash}X}}
\toprule
\multirow[c]{2}{*}[-0.6ex]{Group}
  & \multirow[c]{2}{*}[-0.6ex]{Method}
  & \multicolumn{2}{c}{T-Vis}
  & \multicolumn{2}{c}{T-Hid} \\
\cmidrule(lr){3-4}\cmidrule(lr){5-6}
  & & IoP$\uparrow$ & SR$\uparrow$ & IoP$\uparrow$ & SR$\uparrow$ \\
\midrule
VLA & WALL-OSS-lite & 9.04 & 0.0 & 9.04 & 0.0 \\
\rowcolor{red!8}
VLA & WALL-OSS-lite + AP-SysID & 18.50 & 6.7 & 15.20 & 0.0 \\
VLA & DM0.5 & 9.04 & 0.0 & 9.04 & 0.0 \\
\rowcolor{red!8}
VLA & DM0.5 + AP-SysID & 14.30 & 0.0 & 12.10 & 0.0 \\
VLA & $\pi_{0.5}$ & 9.04 & 0.0 & 9.04 & 0.0 \\
\rowcolor{red!8}
VLA & $\pi_{0.5}$ + AP-SysID & 9.04 & 0.0 & 9.04 & 0.0 \\
\midrule
WAM & VPP2 & 9.11 & 0.0 & 9.22 & 0.0 \\
\rowcolor{red!8}
WAM & VPP2 + AP-SysID & 24.80 & 13.3 & 19.60 & 6.7 \\
WAM & Awomo-0.5 & 9.04 & 0.0 & 9.04 & 0.0 \\
\rowcolor{red!8}
WAM & Awomo-0.5 + AP-SysID & 13.80 & 0.0 & 11.90 & 0.0 \\
WAM & Liber-0 Lite & 9.06 & 0.0 & 9.05 & 0.0 \\
\rowcolor{red!8}
WAM & Liber-0 Lite + AP-SysID & 16.70 & 6.7 & 14.40 & 0.0 \\
\bottomrule
\end{tabularx}
\end{minipage}\par}
\medskip

\begin{supplementlinenumbers}{\rightlinenumbers}
\textbf{AP-SysID improves terminal overlap in zero-shot cross-embodiment transfer, even when the unaugmented policies achieve zero strict successes.} In Table~\ref{tab_s3}, adding AP-SysID increases mean terminal IoP on both T-Vis and T-Hid for five of the six frozen VLA and WAM policies. For example, VPP2's mean IoP rises from 9.11\% to 24.80\% on T-Vis and from 9.22\% to 19.60\% on T-Hid, while $\pi_{0.5}$ remains at 9.04\% on both suites. Strict success also improves for three policies on T-Vis and for VPP2 on T-Hid, with VPP2 reaching 13.3\% and 6.7\%, respectively. These gains come from supplying the estimated physical state while keeping the policy weights frozen.

\end{supplementlinenumbers}
\end{minipage}\par
\clearpage
\endgroup

\twocolumn[{%
\begin{minipage}{\textwidth}
\centering
\captionof{table}{Ablation of estimated force inputs to the AP-SysID estimator in planar (2D) simulation at a total mass of 265\,g, with 30 paired episodes per suite. The shaded MLP w/o force uses the default interaction history without force features. MLP w/ force adds estimated planar contact force and its validity flag to that history. FixedPrior supplies fixed friction and center-of-mass priors. IoU and IoP are reported as percentages, translation error (Err.) in mm, and yaw error (Yaw) in degrees.}
\label{tab_s4}
\scriptsize
\setlength{\tabcolsep}{4pt}
\begin{tabularx}{\textwidth}{l*{8}{>{\centering\arraybackslash}X}}
\toprule
\multirow[c]{2}{*}[-0.6ex]{Method}
  & \multicolumn{4}{c}{T-Vis}
  & \multicolumn{4}{c}{T-Hid} \\
\cmidrule(lr){2-5}\cmidrule(lr){6-9}
  & IoU$\uparrow$ & IoP$\uparrow$ & Err.$\downarrow$ & Yaw$\downarrow$
  & IoU$\uparrow$ & IoP$\uparrow$ & Err.$\downarrow$ & Yaw$\downarrow$ \\
\midrule
FixedPrior & 58.08 & 68.22 & 16.07 & 22.65 & 58.08 & 68.22 & 16.07 & 22.65 \\
\rowcolor{red!8}
MLP w/o force & 62.89 & 72.35 & 16.47 & 20.02 & 59.58 & 69.79 & 15.88 & 23.82 \\
MLP w/ force & 61.52 & 71.36 & 17.32 & 20.55 & 58.14 & 68.41 & 14.60 & 23.50 \\
\bottomrule
\end{tabularx}
\end{minipage}
\vspace{0.6em}
}]

\section{Ablation on Estimated Force Inputs}
\label{sec_suppl_force}

Section~4.5 of the main paper ablates estimator backbones and explicit TCP velocity inputs. We next test whether adding estimated contact force signals to the interaction event improves downstream control. Experiments are conducted in a planar (2D) setting at 265\,g total mass over 30 paired episodes per suite on T-Vis and T-Hid. We compare FixedPrior, the force-free estimator (MLP w/o force), and a variant augmented with estimated planar force and its validity flag (MLP w/ force). All three configurations share the same training data source, paired scene sampling, and MPC parameters, while controller force feedback is preserved across every variant.

\medskip
\textbf{Adding estimated force inputs to the estimator even lowers mean IoU on both T-Vis and T-Hid.} As shown in Table~\ref{tab_s4}, the estimator without force inputs improves mean IoU over FixedPrior by 4.81 and 1.50 percentage points on T-Vis and T-Hid, respectively. Adding estimated force reduces mean IoU by 1.37 and 1.44 points relative to the force-free estimator. The paired comparisons are inconclusive, and translation and yaw errors vary across suites. \textbf{These results support omitting estimated force from the AP-SysID estimator.} 

\section{Physical Parameter Identification Accuracy}
\label{sec_suppl_sysid_acc}

This section evaluates open-loop parameter identification accuracy. The simulation test set contains 28 trajectories and 461 stored prefixes, split into 15 T-Vis and 13 T-Hid trajectories. The real-robot held-out set comprises 4 trajectories, 7 prefixes, and 2 seen physical identities. Errors are averaged over all stored prefixes within each trajectory and then uniformly across trajectories. Table~\ref{tab_s5} reports mean planar center-of-mass (CoM) Euclidean error. Raw denotes the pre-projection CoM estimate $\hat{\mathbf{c}}_t$. Projected denotes $\mathbf{c}_t^*$, the CoM reconstructed from the projected counterweight position.

\begin{table}[!ht]
\centering
\caption{Mean planar CoM Euclidean error (mm, lower is better). Raw and Projected denote the AP-SysID estimates before and after feasible assembly projection. Reduction is the relative error decrease from FixedPrior to Projected. Bold marks the lowest error per test set.}
\label{tab_s5}
\scriptsize
\setlength{\tabcolsep}{3pt}
\renewcommand{\arraystretch}{1.10}
\begin{tabularx}{\columnwidth}{l *{4}{>{\centering\arraybackslash}X}}
\toprule
\multirow[c]{2}{*}[-0.6ex]{Test Set}
  & \multirow[c]{2}{*}[-0.6ex]{FixedPrior}
  & \multicolumn{2}{c}{AP-SysID}
  & \multirow[c]{2}{*}[-0.6ex]{Reduction} \\
\cmidrule(lr){3-4}
  & & Raw & Projected & \\
\midrule
Sim T-Vis & 39.750 & 30.413 & \textbf{28.806} & 27.5\% \\
Sim T-Hid & 38.154 & 28.412 & \textbf{26.370} & 30.9\% \\
Real Held-Out & 42.007 & 7.506 & \textbf{7.331} & 82.5\% \\
\bottomrule
\end{tabularx}
\end{table}

\textbf{AP-SysID reduces planar CoM error before projection, and the feasible assembly projection $\Pi_{\mathcal{W}}$ further lowers final error on both simulation and real-robot held-out sets.} As shown in Table~\ref{tab_s5}, mean planar CoM Euclidean error decreases from 39.750\,mm to 28.806\,mm (27.5\% reduction) on simulation T-Vis, from 38.154\,mm to 26.370\,mm (30.9\% reduction) on simulation T-Hid, and from 42.007\,mm to 7.331\,mm (82.5\% reduction) on the real held-out set. The real held-out row uses the fine-tuned real-robot checkpoint rather than the simulation checkpoint.

\medskip
\textbf{Mean planar CoM error decreases overall on both suites.} In Figure~\ref{fig_s1}, the projected AP-SysID estimate improves from 42.33\,mm at event 0 to 18.69\,mm at event 10 on T-Vis, and from 40.42\,mm to 21.72\,mm on T-Hid.

\begin{table}[!ht]
\centering
\caption{Per-parameter open-loop errors on the simulation test suites. Friction $\mu$ is dimensionless, and all CoM errors are in mm. Raw and Projected are the AP-SysID estimates before and after feasible assembly projection. Bold marks the lowest error per suite and metric.}
\label{tab_s6}
\scriptsize
\setlength{\tabcolsep}{3pt}
\renewcommand{\arraystretch}{1.10}
\begin{tabularx}{\columnwidth}{l l *{4}{>{\centering\arraybackslash}X}}
\toprule
Suite & Method & $\mu$ MAE$\downarrow$ & CoM-x MAE$\downarrow$ & CoM-y MAE$\downarrow$ & Planar CoM Err.$\downarrow$ \\
\midrule
T-Vis & FixedPrior & \textbf{0.10172} & 33.670 & \textbf{10.097} & 39.750 \\
T-Vis & Raw & 0.11608 & 22.863 & 13.320 & 30.413 \\
T-Vis & Projected & 0.11608 & \textbf{21.904} & 12.288 & \textbf{28.806} \\
\midrule
T-Hid & FixedPrior & \textbf{0.10929} & 31.139 & \textbf{11.650} & 38.154 \\
T-Hid & Raw & 0.13084 & 18.722 & 15.302 & 28.412 \\
T-Hid & Projected & 0.13084 & \textbf{17.551} & 13.869 & \textbf{26.370} \\
\bottomrule
\end{tabularx}
\end{table}

\textbf{In open-loop evaluation, the projected AP-SysID estimate reduces planar CoM Euclidean error and CoM-$x$ MAE on both suites.} As shown in Table~\ref{tab_s6}, the mean planar CoM Euclidean error across the simulation test trajectories is 39.009\,mm for FixedPrior, 29.484\,mm for Raw, and 27.675\,mm for Projected.

\onecolumn
\begingroup
\raggedbottom
\ifdefined\nolinenumbers\nolinenumbers\fi
\noindent\begin{minipage}[t]{\dimexpr(\textwidth-\columnsep)/2\relax}
\vspace{0pt}
\setlength{\baselineskip}{11pt}
\noindent\begin{minipage}{\linewidth}
    \centering
    \includegraphics[width=\linewidth]{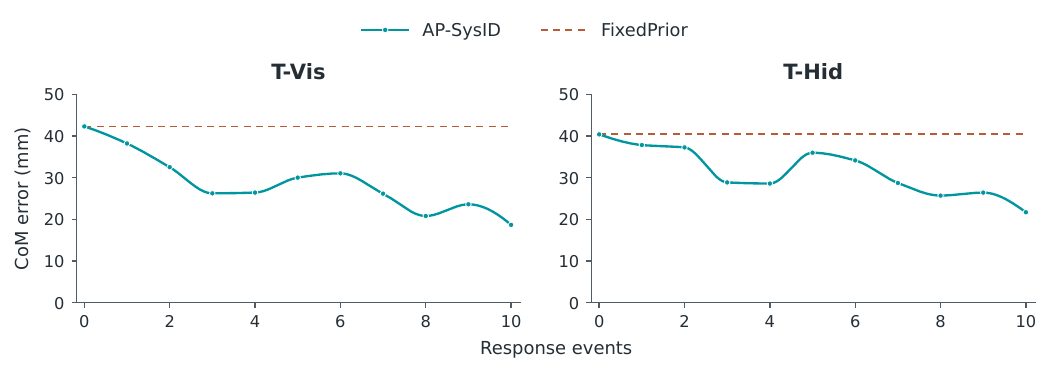}
    \captionsetup{hypcap=false,skip=10pt}
    \captionof{figure}{Mean planar CoM Euclidean error (mm) versus the number of valid observation-response events in a 265\,g simulation replay on T-Vis (left) and T-Hid (right). The teal AP-SysID curves show the projected CoM estimate $\mathbf{c}_t^*$, and the dashed lines show FixedPrior. Markers show the observed means, and the curves pass through them using shape-preserving interpolation.}
    \label{fig_s1}
\end{minipage}\par
\vspace{12pt}
\begin{supplementlinenumbers}{\leftlinenumbers}
\noindent Together with the closed-loop ablation in Section~\ref{sec_suppl_ctrl}, updating CoM alone (CoM-only) reaches 46.19\% and 44.14\% mean IoU on T-Vis and T-Hid, close to Full (47.03\% and 44.74\%) and above FixedPrior (36.64\% and 34.29\%), while cutting translation error from 38.24 and 42.61\,mm to 17.56 and 22.11\,mm. These open-loop parameter errors complement the closed-loop control results in Section~\ref{sec_suppl_ctrl}.

\smallskip

\section{Control Contribution Ablation}
\label{sec_suppl_ctrl}

To disentangle the individual closed-loop control contributions of online CoM and friction ($\mu$) updates, we evaluate five conditions under the same single-step MPC setup. FixedPrior keeps both CoM and $\mu$ at fixed prior values throughout each episode, CoM-only estimates CoM online while fixing $\mu$, Friction-only fixes CoM while estimating $\mu$ online, Full estimates both online, and OraclePrior provides ground-truth CoM and $\mu$ as a privileged reference. Table~\ref{tab_s7} summarizes these five conditions.

\smallskip
The four non-oracle conditions form a $2\times2$ design. Comparing either single-update condition with FixedPrior measures its effect with the other parameter fixed. Comparing Full with CoM-only measures the incremental effect of updating friction when CoM is already updated.

\medskip
All conditions use a total mass of 265\,g, and online-estimation variants load the same frozen checkpoint without retraining.
\end{supplementlinenumbers}
\end{minipage}\hfill%
\begin{minipage}[t]{\dimexpr(\textwidth-\columnsep)/2\relax}
\vspace{0pt}
\setlength{\baselineskip}{11pt}
\smallskip
\noindent\begin{minipage}{\linewidth}
\centering
\captionsetup{hypcap=false}
\captionof{table}{Five-condition closed-loop control design. All conditions share the same single-step MPC planner and hyperparameters.}
\label{tab_s7}
\footnotesize
\setlength{\tabcolsep}{2.25pt}
\renewcommand{\arraystretch}{1.28}
\begin{tabularx}{\linewidth}{l *{2}{>{\centering\arraybackslash}X}}
\toprule
Condition & CoM Sent to MPC & $\mu$ Sent to MPC \\
\midrule
FixedPrior & Fixed prior & Fixed prior \\
CoM-only & Online estimate & Fixed prior \\
Friction-only & Fixed prior & Online estimate \\
\rowcolor{red!8}
Full & Online estimate & Online estimate \\
OraclePrior & Ground-truth CoM & Ground-truth $\mu$ \\
\bottomrule
\end{tabularx}
\end{minipage}\par
\vspace{12pt}
\begin{supplementlinenumbers}{\rightlinenumbers}
\noindent Only the physical parameters passed to MPC vary across conditions, while planner hyperparameters, test scenes, observation noise, interaction budgets, projection rules, and scoring criteria remain identical. Each condition executes the full closed-loop pipeline independently without reusing trajectories across conditions. Table~\ref{tab_s8} reports the results across 15 episodes per suite per condition.

\vspace{10pt}
\noindent\textbf{CoM updates account for most of the gains in overlap and translation.}\par
\noindent Relative to FixedPrior, CoM-only raises mean IoU by 9.55 and 9.85 percentage points on T-Vis and T-Hid, respectively, and reduces mean translation error by 20.68 and 20.50\,mm (Table~\ref{tab_s8}). Full improves mean IoU over CoM-only by 0.84 and 0.60 percentage points on T-Vis and T-Hid, respectively. Both conditions record one strict success per suite.

\vspace{10pt}
\noindent\textbf{Friction updates alone yield modest changes in overlap.}\par
\noindent Relative to FixedPrior, mean IoU changes by $-0.22$ and $+2.44$ points, with zero strict successes on either suite. On T-Hid, Friction-only achieves the lowest mean yaw error among the non-oracle conditions (16.62$^\circ$).

\vspace{10pt}
\noindent\textbf{OraclePrior shows headroom in yaw and strict success.}\par
\noindent Relative to Full, OraclePrior lowers mean yaw error from 18.08$^\circ$ to 12.54$^\circ$ on T-Vis and from 20.85$^\circ$ to 9.78$^\circ$ on T-Hid. Its mean translation error is 0.52\,mm higher on T-Vis and 1.15\,mm higher on T-Hid. Strict success rises from 1/15 per suite to 6/15 on T-Vis and 7/15 on T-Hid.
\end{supplementlinenumbers}
\end{minipage}\par
\vfill
\noindent\begin{minipage}{\textwidth}
\centering
\captionsetup{hypcap=false}
\captionof{table}{Five-condition closed-loop MPC comparison on VIP-Bench. IoU, IoP, and SR are in percentages, Err. in mm, and Yaw in degrees, evaluated over 15 episodes per suite per condition (150 episodes total). Shading marks Full.}
\label{tab_s8}
\footnotesize
\setlength{\tabcolsep}{2.25pt}
\renewcommand{\arraystretch}{1.28}
\begin{tabularx}{\textwidth}{l*{10}{>{\centering\arraybackslash}X}}
\toprule
 & \multicolumn{5}{c}{T-Vis} & \multicolumn{5}{c}{T-Hid} \\
\cmidrule(lr){2-6}\cmidrule(lr){7-11}
Method & IoU$\uparrow$ & IoP$\uparrow$ & Err.$\downarrow$ & Yaw$\downarrow$ & SR$\uparrow$ & IoU$\uparrow$ & IoP$\uparrow$ & Err.$\downarrow$ & Yaw$\downarrow$ & SR$\uparrow$ \\
\midrule
FixedPrior & 36.64 & 49.60 & 38.24 & 18.18 & 0.0 & 34.29 & 47.34 & 42.61 & 17.94 & 0.0 \\
CoM-only & 46.19 & 61.51 & 17.56 & 18.64 & 6.7 & 44.14 & 59.02 & 22.11 & 21.11 & 6.7 \\
Friction-only & 36.42 & 49.25 & 39.96 & 18.72 & 0.0 & 36.73 & 49.50 & 41.20 & 16.62 & 0.0 \\
\rowcolor{red!8}
Full & 47.03 & 62.22 & 17.51 & 18.08 & 6.7 & 44.74 & 59.52 & 21.71 & 20.85 & 6.7 \\
\midrule
OraclePrior & 62.34 & 73.28 & 18.03 & 12.54 & 40.0 & 60.12 & 70.36 & 22.86 & 9.78 & 46.7 \\
\bottomrule
\end{tabularx}
\end{minipage}\par
\clearpage
\endgroup

\begingroup
\raggedbottom
{\ifdefined\nolinenumbers\nolinenumbers\fi
\noindent\begin{minipage}[t]{\dimexpr(\textwidth-\columnsep)/2\relax}
\vspace{0pt}
\begin{supplementlinenumbers}{\leftlinenumbers}
\section{Comparison with Related Methods}
\label{sec_suppl_related}

\noindent We compare AP-SysID with RMA-style and three Phys2Real-adapted configurations under a shared single-step MPC and evaluation protocol. All conditions share the public observation schedule, feasible assembly projection $\Pi_{\mathcal{W}}$, paired test scenes, and scoring criteria. Active probing is disabled. Table~\ref{tab_s9} summarizes the inputs and estimated parameters, and Table~\ref{tab_s10} shows comparable training compute across the learned estimators.

\medskip
\noindent\textbf{Estimator inputs.}
AP-SysID uses a frozen three-layer MLP over 12-scalar events. The adapted history estimators use 18D observations: object pose (7D), goal pose (7D), previous action (2D), and TCP position (2D). Known geometry lifts the public RGB yaw estimate to a quaternion. The previous action is the planar offset from the TCP at submission to the commanded endpoint, divided by 0.03 and clipped to $[-1,1]$. Histories are zero-padded and updated at shared decision timestamps.
\end{supplementlinenumbers}

\vspace{12pt}
\noindent\begin{minipage}{\linewidth}
\centering
\captionsetup{hypcap=false}
\captionof{table}{Estimator inputs and outputs. VLM-only, History-only, and VLM+History are Phys2Real-adapted variants. All three fix $\mu=0.5$. History-only and VLM+History also fix $c_y=0$.}
\label{tab_s9}
\footnotesize
\setlength{\tabcolsep}{3pt}
\renewcommand{\arraystretch}{1.24}
\begin{tabularx}{\linewidth}{l >{\raggedright\arraybackslash}X l}
\toprule
Estimator & Input & Estimated parameters \\
\midrule
AP-SysID & Latest 30 interaction events & $\mu, c_x, c_y$ \\
RMA-style & 50 raw steps incl. current & $\mu, c_x, c_y$ \\
VLM-only & Initial RGB frame & $c_x, c_y$ \\
History-only & 10 past raw steps excl. current & $c_x$ \\
VLM+History & Initial RGB + same 10 raw steps & Fused $c_x$ \\
\bottomrule
\end{tabularx}
\end{minipage}

\vspace{12pt}
\begin{supplementlinenumbers}{\leftlinenumbers}
\noindent\textbf{RMA-style estimator.}
RMA-style uses a two-layer step transform and four temporal convolutions (kernel sizes 9, 7, 5, 3 and strides 2, 2, 1, 1), with LayerNorm, ReLU, channel width 10, and pre-output width 32. It replaces the latent teacher target with MSE on $[\mu,10c_x,10c_y]$ and uses Adam at $10^{-4}$, omitting the PPO teacher, base policy, and depth branch.
\end{supplementlinenumbers}
\end{minipage}\hfill%
\begin{minipage}[t]{\dimexpr(\textwidth-\columnsep)/2\relax}
\vspace{0pt}
\noindent\begin{minipage}{\linewidth}
\centering
\captionsetup{hypcap=false}
\captionof{table}{Estimator size and training compute. History-only and VLM+History share the Phys2Real-adapted ensemble, while VLM-only queries a pretrained VLM. GFLOPs sum linear and convolutional forward and backward passes across all members (2 FLOPs per MAC), excluding normalization, activations, losses, optimizer updates, VLM queries, and MPC.}
\label{tab_s10}
\footnotesize
\setlength{\tabcolsep}{1.5pt}
\renewcommand{\arraystretch}{1.17}
\begin{tabularx}{\linewidth}{@{\hspace{2pt}}l*{5}{>{\centering\arraybackslash}X}@{\hspace{2pt}}}
\toprule
Method & Members & Params & Updates & Batch & GFLOPs \\
\midrule
AP-SysID & 1 & 54,854 & 8,000 & 32 & 60.36 \\
RMA-style & 1 & 4,251 & 8,000 & 32 & 59.65 \\
Phys2Real-adapted & 10 & 54,000 & 8,000 & 32 & 57.29 \\
\bottomrule
\end{tabularx}
\end{minipage}

\vspace{12pt}

\begin{supplementlinenumbers}{\rightlinenumbers}
\noindent\textbf{Phys2Real history estimator.}
The ensemble retains 10 ReLU MLPs, each with widths 27, 14, and 7 and mean and variance heads for $10c_x$. Members share training batches and use Gaussian NLL with Adam ($3\times10^{-3}$ learning rate, $10^{-5}$ weight decay). Ensemble variance adds the mean predicted variance and the unbiased sample variance of the member means.

\medskip
\noindent\textbf{Visual priors.}
Three \texttt{deepseek-v4.1-flash} queries on the initial frame yield means and self-reported standard deviations, which are averaged with a 5\,mm standard-deviation floor. The prompt requests higher uncertainty for hidden counterweights. The prior stays fixed per episode. VLM+History fuses its $c_x$ with the estimate from the same frozen ensemble used by History-only via inverse-variance weighting.

\vspace{10pt}
\noindent\textbf{Training for the comparison.}
For Table~\ref{tab_s11}, we retrain AP-SysID, RMA-style, and the
Phys2Real history ensemble on a common simulation split of 176
trajectories (119 training, 29 validation, and 28 test). The comparison
uses these newly trained checkpoints. All three estimators are trained
for 8,000 updates with a batch size of 32. RMA-style and the Phys2Real
history ensemble fit normalization on the training split.
\medskip

\noindent\textbf{Closed-loop results.}
AP-SysID leads both suites in mean IoU and IoP (Table~\ref{tab_s11}). Its IoU is 47.07\% on T-Vis and 44.42\% on T-Hid, up 7.63 and 6.26 percentage points over VLM+History and History-only, respectively.
\end{supplementlinenumbers}
\end{minipage}\par}

\vspace{8pt plus 1fill}
{\ifdefined\nolinenumbers\nolinenumbers\fi
\noindent\begin{minipage}{\textwidth}
\centering
\captionsetup{hypcap=false}
\captionof{table}{Closed-loop comparison under shared single-step MPC over 15 paired episodes per suite. Scenes, goals, $\mu$, and counterweight placements are matched within each pair. IoU, IoP, and SR are in percentages, Err. in mm, and Yaw in degrees. Shading marks AP-SysID.}
\label{tab_s11}
\footnotesize
\setlength{\tabcolsep}{4pt}
\renewcommand{\arraystretch}{1.25}
\begin{tabularx}{\textwidth}{l*{10}{>{\centering\arraybackslash}X}}
\toprule
 & \multicolumn{5}{c}{T-Vis} & \multicolumn{5}{c}{T-Hid} \\
\cmidrule(lr){2-6}\cmidrule(lr){7-11}
Method & IoU$\uparrow$ & IoP$\uparrow$ & Err.$\downarrow$ & Yaw$\downarrow$ & SR$\uparrow$ & IoU$\uparrow$ & IoP$\uparrow$ & Err.$\downarrow$ & Yaw$\downarrow$ & SR$\uparrow$ \\
\midrule
\rowcolor{red!8}
AP-SysID & 47.07 & 62.25 & 17.49 & 18.08 & 6.7 & 44.42 & 59.16 & 22.40 & 21.01 & 6.7 \\
RMA-style & 36.51 & 51.83 & 22.44 & 26.55 & 0.0 & 36.46 & 52.04 & 21.76 & 25.98 & 0.0 \\
Phys2Real-adapted (VLM-only) & 37.29 & 52.06 & 30.33 & 24.82 & 0.0 & 34.78 & 47.87 & 42.53 & 17.50 & 0.0 \\
Phys2Real-adapted (History-only) & 37.73 & 53.90 & 22.46 & 24.21 & 0.0 & 38.16 & 54.29 & 22.16 & 22.80 & 0.0 \\
Phys2Real-adapted (VLM+History) & 39.44 & 54.82 & 30.60 & 21.56 & 0.0 & 37.90 & 53.59 & 21.21 & 23.78 & 0.0 \\
\bottomrule
\end{tabularx}
\end{minipage}\par}
\vspace{6pt}
\clearpage
\endgroup
\twocolumn[{%
\begin{minipage}{\textwidth}
\centering
\captionsetup{hypcap=false}
\captionof{table}{Closed-loop MPC results on the offset cross block for Cross-Vis and Cross-Hid, with 15 episodes per suite per condition. IoU, IoP, and SR are in percentages, Err. in mm, and Yaw in degrees. Shading marks AP-SysID retrained on this geometry.}
\label{tab_s12}
\scriptsize
\setlength{\tabcolsep}{4pt}
\begin{tabularx}{\textwidth}{l*{10}{>{\centering\arraybackslash}X}}
\toprule
 & \multicolumn{5}{c}{Cross-Vis} & \multicolumn{5}{c}{Cross-Hid} \\
\cmidrule(lr){2-6}\cmidrule(lr){7-11}
Method & IoU$\uparrow$ & IoP$\uparrow$ & Err.$\downarrow$ & Yaw$\downarrow$ & SR$\uparrow$ & IoU$\uparrow$ & IoP$\uparrow$ & Err.$\downarrow$ & Yaw$\downarrow$ & SR$\uparrow$ \\
\midrule
FixedPrior & 41.60 & 53.43 & 34.80 & 17.13 & 6.7 & 40.49 & 52.69 & 35.53 & 16.15 & 6.7 \\
\rowcolor{red!8}
AP-SysID & 46.50 & 62.42 & 18.64 & 19.00 & 6.7 & 46.78 & 61.79 & 17.21 & 20.00 & 6.7 \\
\midrule
OraclePrior & 58.24 & 68.75 & 23.83 & 10.10 & 26.7 & 57.19 & 68.16 & 24.70 & 10.42 & 33.3 \\
\bottomrule
\end{tabularx}
\end{minipage}
\vspace{12pt}
}]

\section{Adaptation to a New Object Geometry}
\label{sec_suppl_ood}

We test whether the AP-SysID training and control pipeline remains effective when retrained on an offset cross-shaped block (Figure~\ref{fig_s2}). The block has a $250 \times 50$\,mm vertical stem, a $150 \times 50$\,mm crossbar, and a thickness of 40\,mm. The stem extends 50\,mm above and 150\,mm below the crossbar. A 140\,g base and one $30 \times 30 \times 15$\,mm ballast of 125\,g give a total mass of 265\,g.

\medskip
The object frame origin is on the stem centerline, 100\,mm above the bottom tip. The three fixed test centers are $L=(67,50)$, $R=(67,-50)$, and $B=(-83,0)$\,mm. Each episode uses one ballast with its footprint entirely inside the block outline. Randomized ballast centers are sampled from the same feasible region. Simulation, MPC rollouts, visual contours, and scoring share the geometry definition.

\medskip
\noindent\textbf{Training.}
We follow the simulation data collection, filtering, and optimization pipeline in Section~\ref{sec_suppl_impl}. Of 2,304 collected trajectories, 260 are retained and split into 164 training, 53 validation, and 43 test trajectories. The estimator takes $T=30$ 12-scalar events ($12T$ inputs), trains from scratch for 8,000 updates at batch size 32, and uses normalization fitted solely on the training split. We deploy the frozen step-8,000 checkpoint. All three fixed test centers also appear in the training and validation splits.

\medskip
\noindent\textbf{Closed-loop protocol.}
FixedPrior, AP-SysID, and OraclePrior use the same single-step MPC planner on paired Cross-Vis and Cross-Hid suites. The three fixed centers and five base scenes yield 15 episodes per suite per condition, for 90 episodes total. Each episode allows up to 20 decision steps, a 90\,s total budget, and an 82\,s task cutoff. Strict success requires terminal translation error $\le 7$\,mm, yaw error $\le 7^\circ$, maximum object lift $< 10$\,mm, and return to the home pose.

\medskip
This evaluation tests the reuse of the training recipe on a new block outline at fixed total mass and under standard friction bounds. The closed-loop comparison uses ballast locations represented in the retraining data.

\newpage
\noindent\begin{minipage}{\columnwidth}
    \centering
    \includegraphics[width=\linewidth]{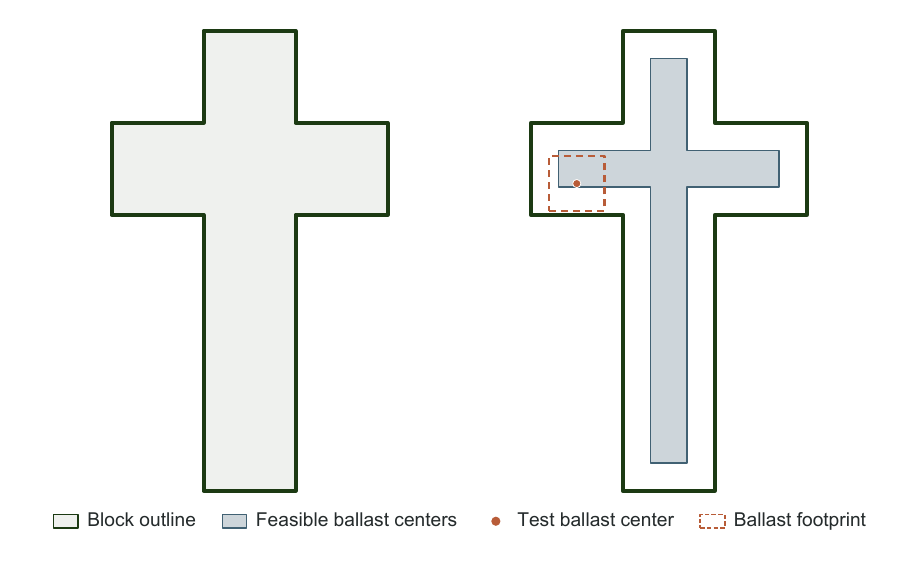}
    \captionsetup{hypcap=false,skip=10pt}
    \captionof{figure}{Offset cross geometry and an example ballast placement. The left panel shows the block outline. The right panel shows the feasible region for ballast centers in blue-gray, one test center as an orange dot, and its footprint as a dashed outline.}
    \label{fig_s2}
\end{minipage}\par
\vspace{12pt}

\noindent\textbf{Closed-loop results.}
After retraining on the new geometry, AP-SysID improves terminal
alignment over FixedPrior on both suites (Table~\ref{tab_s12}).
Mean IoU increases by 4.90 percentage points on Cross-Vis and
6.29 on Cross-Hid, while mean IoP increases by 8.99 and 9.10 points,
respectively. Mean translation error drops from 34.80 to 18.64\,mm
on Cross-Vis and from 35.53 to 17.21\,mm on Cross-Hid, reductions
of 46.4\% and 51.6\%, respectively.

\medskip
With access to ground-truth physical parameters, OraclePrior
achieves the highest mean IoU and strict success rate on both suites,
with success rates of 26.7\% on Cross-Vis and 33.3\% on Cross-Hid.
\textbf{The AP-SysID results show that the same estimator architecture and training recipe improve terminal overlap and positioning after retraining on the new geometry.}

\twocolumn[{
\begin{minipage}{\textwidth}
\centering
\captionof{table}{Agentic manipulation results across API backends on T-Vis and T-Hid over 15 episodes per suite per condition. IoU, IoP, and SR are in percentages, Err. in mm, and Yaw in degrees. Shading marks methods augmented with AP-SysID.}
\label{tab_s13}
\scriptsize
\setlength{\tabcolsep}{3.5pt}
\begin{tabularx}{\textwidth}{l l *{10}{>{\centering\arraybackslash}X}}
\toprule
 & & \multicolumn{5}{c}{T-Vis} & \multicolumn{5}{c}{T-Hid} \\
\cmidrule(lr){3-7}\cmidrule(lr){8-12}
Model & Method & IoU$\uparrow$ & IoP$\uparrow$ & Err.$\downarrow$ & Yaw$\downarrow$ & SR$\uparrow$ & IoU$\uparrow$ & IoP$\uparrow$ & Err.$\downarrow$ & Yaw$\downarrow$ & SR$\uparrow$ \\
\midrule
\rowcolor{red!8}
DeepSeek Flash & PyRUA-Lean + AP-SysID & 57.85 & 71.44 & 19.09 & 7.10 & 20.0 & 52.09 & 63.09 & 35.40 & 7.40 & 6.7 \\
DeepSeek Flash & PyRUA-Lean & 50.56 & 63.92 & 29.49 & 8.84 & 13.3 & 42.87 & 58.12 & 30.30 & 13.34 & 0.0 \\
\rowcolor{red!8}
DeepSeek Flash & PhyAgentOS + AP-SysID & 57.89 & 70.58 & 16.97 & 10.54 & 6.7 & 64.86 & 75.82 & 18.60 & 7.44 & 20.0 \\
DeepSeek Flash & PhyAgentOS & 58.30 & 69.56 & 29.34 & 5.43 & 20.0 & 59.16 & 72.99 & 18.28 & 6.05 & 13.3 \\
\midrule
\rowcolor{red!8}
GPT-6.1-Sol & PyRUA-Lean + AP-SysID & 75.17 & 85.18 & 9.24 & 3.32 & 46.7 & 70.19 & 81.38 & 11.92 & 4.81 & 46.7 \\
GPT-6.1-Sol & PyRUA-Lean & 70.96 & 80.38 & 15.03 & 4.25 & 46.7 & 61.66 & 72.84 & 21.02 & 5.71 & 33.3 \\
\rowcolor{red!8}
GPT-6.1-Sol & PhyAgentOS + AP-SysID & 74.68 & 83.63 & 12.11 & 2.77 & 46.7 & 74.52 & 84.56 & 8.97 & 4.96 & 46.7 \\
GPT-6.1-Sol & PhyAgentOS & 70.09 & 80.41 & 12.76 & 8.12 & 40.0 & 68.09 & 78.17 & 14.47 & 5.84 & 53.3 \\
\bottomrule
\end{tabularx}
\end{minipage}
\vspace{1.2em}
}]

\section{Cross-Model Generalization}
\label{sec_suppl_models}

We evaluate PyRUA-Lean and PhyAgentOS with and without AP-SysID under two API backends, DeepSeek V4.1 Flash and GPT-6.1-Sol. Table~\ref{tab_s13} includes the DeepSeek results from the main paper (Table~\ref{tab_sim_main}). Within each framework, we hold the base prompts, tool interfaces, test scenes, interaction budgets, and scoring rules fixed. All augmented agents use the same frozen AP-SysID weights. Each backend--framework--condition combination is evaluated over 15 episodes per suite.

\medskip
\textbf{AP-SysID improves terminal overlap overall on both tested backends.} Averaged equally across PyRUA-Lean, PhyAgentOS, and their two test suites, AP-SysID raises mean IoU by 5.45 percentage points with DeepSeek Flash and 5.94 points with GPT-6.1-Sol (Table~\ref{tab_s13}). Mean IoU improves in seven of eight comparisons, and mean IoP improves in all eight. The gains extend to hidden counterweights, with mean IoU increasing by 5.70--9.22 points across all four T-Hid comparisons. Strict success improves in five of eight comparisons. These results support using the same frozen AP-SysID module as a physical-state plug-in across both tested backends.



%
%


\end{document}